\documentclass{article}
\usepackage{graphicx} 
\usepackage{enumitem}
\usepackage{xcolor}
\usepackage{geometry}[left=2.5cm,right=2.5cm,top=2.5cm,bottom=2.5cm]
\usepackage{xurl}
\usepackage{hyperref}
\usepackage{multirow}
\usepackage{longtable}
\usepackage{caption}
\usepackage{pdflscape}
\usepackage[
  backend=biber,
  citestyle=ama,
  bibstyle=ama,
  sorting=none,
  doi=true,
  url=true
]{biblatex}
\DeclareFieldFormat{journal}{#1}
\DeclareCaptionLabelFormat{supcontinued}{#1~#2 (Continued)}
\usepackage{listings}
\usepackage{authblk}

\lstdefinelanguage{bash}{
  keywords={cd,ls,mkdir,rm,cp,mv,echo,cat},
  sensitive=true
}

\newcommand{\promptsize}{\fontsize{6pt}{6.3pt}\selectfont}

\lstnewenvironment{prompt}
  {\lstset{
    basicstyle=\ttfamily\promptsize,
    breaklines=true,
    breakindent=0pt,
    breakautoindent=false,
    columns=fullflexible,
    frame=single,
    aboveskip=0.3em,
    belowskip=0.3em,
    framesep=2pt,
    literate={ä}{{\"a}}1 {ö}{{\"o}}1 {ü}{{\"u}}1
             {Ä}{{\"A}}1 {Ö}{{\"O}}1 {Ü}{{\"U}}1
             {ß}{{\ss}}1
  }}
{}
\usepackage{newfloat}
\usepackage{caption}
\usepackage{cleveref}
\usepackage{placeins}
\usepackage{subcaption}
\usepackage{adjustbox}
\usepackage{tikz} \usetikzlibrary{arrows.meta,positioning}

\usepackage{verbatim}

\DeclareFloatingEnvironment[
  fileext=losf,
  listname={List of Supplementary Figures},
  name=Supplementary Figure
]{suppfigure}

\renewcommand{\_}{\raisebox{0.5pt}{\underline{\phantom{-}}}}

\crefname{suppfigure}{Supplementary Figure}{Supplementary Figures}
\Crefname{suppfigure}{Supplementary Figure}{Supplementary Figures}

\DeclareFloatingEnvironment[
  fileext=lost,
  listname={List of Supplementary Tables},
  name=Supplementary Table
]{supptable}

\crefname{supptable}{Supplementary Table}{Supplementary Tables}
\Crefname{supptable}{Supplementary Table}{Supplementary Tables}

\title{Privacy-Preserving Classification of German Thoracic CT
Reports Under Resource Constraints Using Large Language
Models and Fine-Tuned Encoders}

\date{}
\author[a]{Franziska Weber}
\author[a]{Tri-Thien Nguyen}
\author[b]{Nadine Bayerl}
\author[c]{Johanna P. Müller}
\author[a]{Siming Bayer}
\author[a]{Andreas Maier}
\author[c]{Bernhard Kainz}
\author[b]{Matthias S. May}
\author[b]{Michael Uder}
\author[b]{Niklas A. Lackner}

\affil[a]{Pattern Recognition Lab, Department of Computer Science, Friedrich-Alexander-University Erlangen-Nürnberg, Erlangen, Germany}
\affil[b]{Institute of Radiology, University Hospital Erlangen, Friedrich-Alexander-University Erlangen-Nürnberg, Erlangen, Germany}
\affil[c]{Department Artificial Intelligence in Biomedical Engineering, Friedrich-Alexander-University Erlangen-Nürnberg, Erlangen, Germany}

\begin{document}

\maketitle
\begin{abstract}
\vspace*{-0.35cm}
\noindent
\begin{itemize}[leftmargin=*]
    \item[] \textbf{Purpose:} To evaluate local large language models (LLMs) and ModernBERT variants for privacy-preserving retrospective curation of thoracic computed tomography (CT) report datasets in a resource-constrained hospital setting, using a radiologist-defined report-section-based proxy for the actionability of findings.
    
    \item[] \textbf{Materials and Methods:} In this retrospective study, German adult thoracic CT reports from 2020 to 2025 were used  to create patient-disjoint subsets for model development ($n = 1000$), internal in-distribution \hbox{($n = 800$)}, and temporal holdout testing ($n = 200$). External testing used English CT-RATE reports ($n = 1000$). Reports were manually labeled as normal, findings-level abnormal, or impression-level abnormal, corresponding to no current lung abnormality, a current lung abnormality mentioned only in the findings, or a current lung abnormality mentioned in the impressions. Fine-tuned ModernBERT models, CPU-based small LLMs, and GPU-based large LLMs were evaluated across model variants, prompting strategies, and original German versus English-translated internal reports. The best configuration per model category by macro F1 was evaluated on the test sets using class-wise F1, macro F1, accuracy, and output-format failure rate. Paired bootstrap testing with 10 000 iterations compared macro F1 between final model configurations. 
    
    \item[] \textbf{Results:} GPT-OSS 120B with rule-guided prompting achieved the highest macro F1 on the internal in-distribution (0.96), temporal holdout (0.99), and external (0.98) test sets, significantly outperforming the second-best model. BioClinical-ModernBERT-base achieved macro F1 0.92, 0.93, and 0.51, and Llama 3.1 8B with two-step prompting 0.70, 0.75, and 0.77. 
    \item[] \textbf{Conclusion:} GPT-OSS 120B performed best and most robust, while BioClinical-Modern\-BERT-base provided a fast CPU-feasible option for internal retrospective dataset curation. 
\end{itemize}
\end{abstract}


\section{Introduction}
Radiology departments face rising imaging volumes, with thoracic computed tomography (CT) contributing substantially to this workload \cite{bruls2020workload}. This burden is expected to increase further with lung cancer screening programs, including established screening in the United States \cite{verma2025low} and newly introduced screening in Germany  \cite{gba2025lungenkrebs}, where many examinations are reviewed to detect relatively few clinically relevant abnormalities \cite{nair2011european}.

Artificial intelligence (AI) may support radiologists by identifying examinations requiring no further intervention, thereby allowing the prioritization of clinically relevant cases. However, developing such systems requires large, accurately labeled datasets. Hospital report archives are extensive, but typically unstructured, unlabeled, and subject to privacy regulations. 

Automated report classification enables retrospective dataset curation. Earlier approaches used rule-based tools or encoder-based models, including CheXpert \cite{irvin2019chexpert} and CheXbert \cite{smit2020combining} for chest radiography reports. Rule-based systems require domain- and language-specific engineering and may struggle with heterogeneous phrasing or negation \cite{khosravi2025role}. Encoder-based models require task-specific fine-tuning and may generalize poorly across institutions and languages \cite{le2024performance}.

Large language models (LLMs) can classify text from instructions without task-specific training~\cite{dorfner2024comparing}. Early work used commercial LLMs \cite{fink2023potential}, which are difficult to deploy in hospitals because sensitive data leave the clinical environment. Local LLMs avoid this issue, but require  suitable infrastructure: while small models run on central processing unit (CPU)-only hardware, larger models require graphics processing unit (GPU)-based inference.

Recent work suggests that local LLMs perform comparably to commercial models for information extraction from radiology reports \cite{dorfner2024comparing, nowak2025privacy}. However, most studies focused on English reports~\cite{reichenpfader2024scoping}, prompting effects remain insufficiently understood, because many studies evaluated only few strategies \cite{khosravi2025role,nowak2025privacy,mukherjee2023feasibility,bartels2025text,park2025evaluation}, and external validation is rare \cite{reichenpfader2024scoping}. Additionally, high-performing LLM-based approaches often require GPUs \cite{dorfner2024comparing}, whereas resource-limited hospitals may require CPU-feasible alternatives. 

Radiology reports in this study were structured into findings and impressions. With radiologists at our institution, we defined a report-section-based proxy for actionability: normal, findings-level abnormal if a current lung abnormality appeared only in the findings, or impression-level abnormal if it appeared in the impressions. This reflects local reporting practice, in which impression-level findings are more relevant for follow-up. 

Using German thoracic CT reports as a non-English use case, this study evaluated CPU-feasible small LLMs, fine-tuned bidirectional encoder representations from transformers (BERT)-based encoders, and larger LLMs through institutional GPU-based inference. We assessed prompting strategies, German-to-English translation of internal reports, and robustness on an internal temporal holdout and an external test set representing combined institution, language, and report-style shift. The purpose was to evaluate local LLM- and BERT-based methods for privacy-preserving retrospective dataset curation in resource-limited settings.

\section{Materials and Methods}
This retrospective study evaluated privacy-preserving, resource-constrained methods for classifying thoracic CT reports as normal, findings-level abnormal, or impression-level abnormal. Reporting followed CLAIM 2024 guidelines \cite{tejani2024checklist}. The ethics committee of Friedrich-Alexander-Universität Erlangen-Nürnberg approved the study (no. 25-487-Br) and waived informed consent. Experiments were conducted between January and March 2026. 

\subsection{Data}

\begin{figure}[ht]
    \centering
    \includegraphics[width=0.9\linewidth]{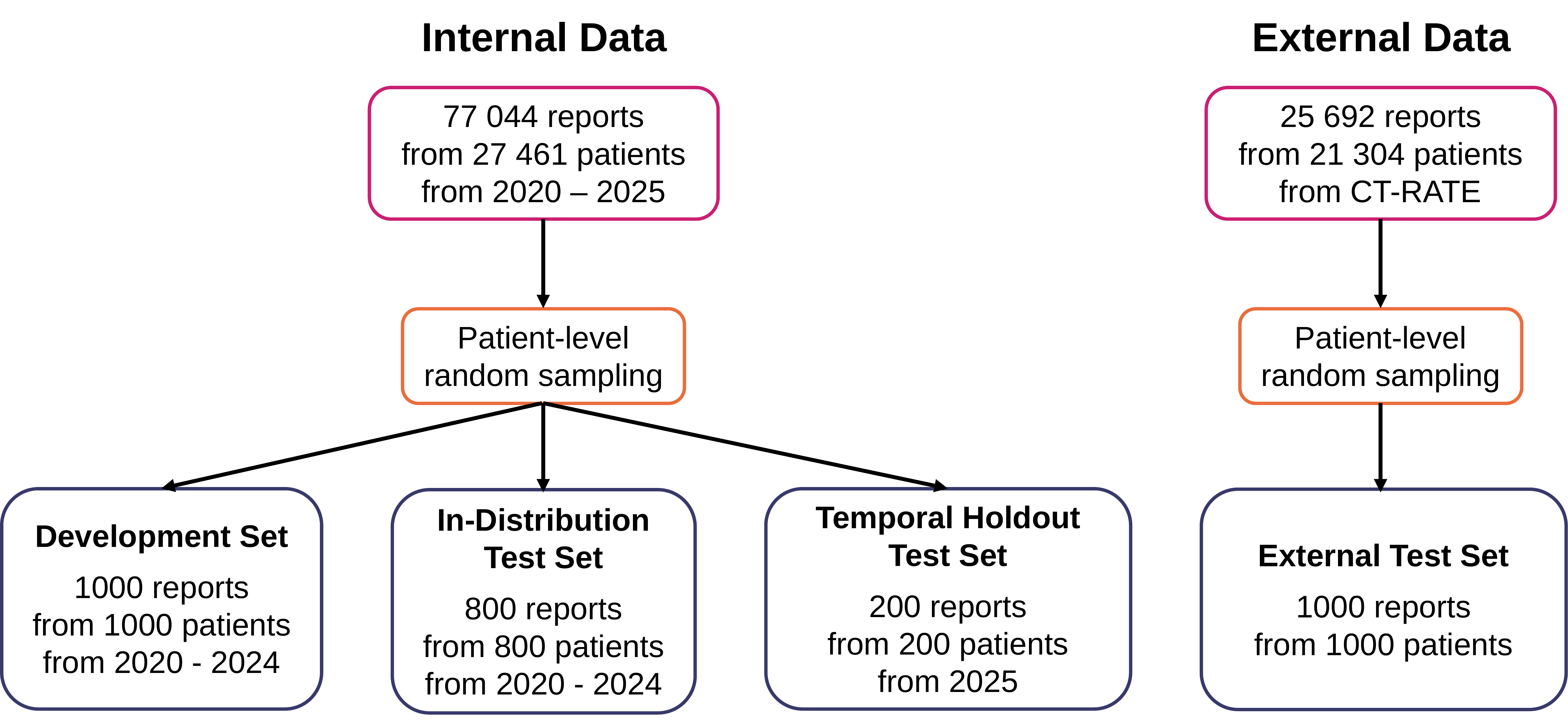}
    \caption{Dataset creation flowchart. The development set and internal in-distribution test set were sampled from internal thoracic computed tomography reports acquired between 2020 and 2024, whereas the internal temporal holdout test set was sampled from internal reports acquired in 2025. The external test set was sampled from the public CT-RATE dataset. Sampling was performed at patient level, with at most one report included per patient and no patient overlap between splits.}
    \label{fig:flow_chart}
\end{figure}

German adult thoracic CT reports from 2020 -- 2025 were extracted at our institution  (cf. \autoref{fig:flow_chart}). After excluding incomplete reports, 77~044 reports from 27~461 patients remained. Patient-disjoint splits with at most one report per patient were created. Reports from 2020 -- 2024 were sampled for development ($n = 1000$) and internal in-distribution testing ($n = 800$). Reports from 2025 were sampled for internal temporal holdout testing ($n = 200$), approximating future local deployment. 

For external testing, 1000 English CT-RATE \cite{hamamci2026generalist} reports from unique patients were randomly selected. CT-RATE comprises 25~692 chest CT examinations acquired between May 2015 and January 2023 at Istanbul Medipol University Mega Hospital, with reports translated from Turkish to English via Google Translate.  

\subsection{Reference Standard}

The labeling schema was defined by three radiologists with 17 (M.S.M.), 9 (N.B.) and 8 years of experience (T.T.N.), using the report division into findings and  impressions. \textit{Normal} (class 0) reports mention no current lung abnormality. \textit{Findings-level abnormal} (class 1) reports mention current lung abnormalities in the findings but not the impressions. \textit{Impression-level abnormal} (class 2) reports mention current lung abnormalities in the impressions. Lung findings included parenchymal, pleural, bronchial, and pulmonary vascular abnormalities. In our institutional reporting style,  abnormalities promoted to the impressions are generally considered relevant for clinical follow-up, whereas abnormalities mentioned only in the findings are typically non-actionable.

All 3000 reports were labeled by a first-year doctoral student in AI for medical imaging (F.W.) after training by T.T.N. To assess intra-rater consistency, F.W. repeated the labeling after two weeks. Intra-rater agreement was 98.50\% (2955/3000; Cohen's $\kappa$~\cite{cohen1960coefficient} 0.97). Disagreements were resolved by repeated report review and mainly due to missed findings (18/45; 40.00\%), incorrect label selection despite correct reasoning (11/45; 24.44\%), historical findings misinterpreted as current (10/45; 22.22\%), and anatomical misattribution (6/45; 13.33\%). For radiologist quality control, T.T.N. independently labeled a random 5\% subset per split (150 reports).  Inter-rater agreement with F.W. was 96.67\% (145/150; Cohen's $\kappa$ 0.94). Disagreements were due to missed
findings (3/5, 60.00\%), historical findings misinterpreted as current (1/5, 20.00\%), and anatomical misattribution (1/5, 20.00\%), and resolved by consensus.

\subsection{Models}

\begin{figure}[ht!]
    \centering
    \includegraphics[width=0.65\linewidth]{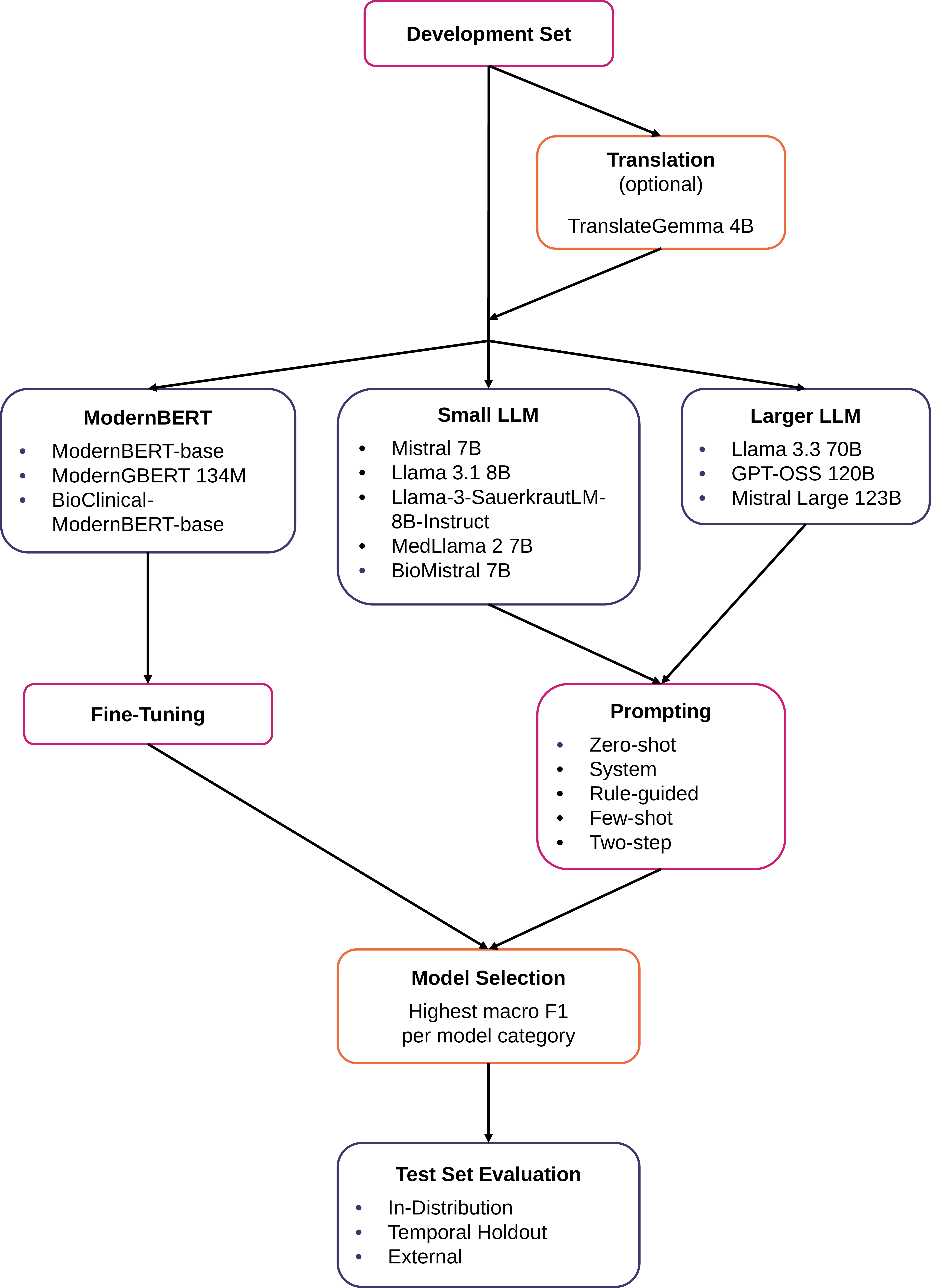}
    \caption{Automated report classification pipeline. Model configurations reflected the available deployment regimes: CPU-only local execution for ModernBERT models and small LLMs, and GPU-based inference services hosted by the institutional Data Integration Centre for larger LLMs. Configurations were evaluated on the internal German development set, with optional English translation. ModernBERT variants were fine-tuned, whereas small and larger LLMs were evaluated using different prompting strategies. Model selection was based on highest macro F1 on the development set. The selected configurations were then  evaluated on the internal in-distribution, internal temporal holdout, and external test sets.}
    \label{fig:pipeline_flow_chart}
\end{figure}

Three local model categories were evaluated: ModernBERT encoders \cite{warner2025smarter}, small LLMs with at most 8 billion, and larger LLMs with at least 70 billion parameters (cf. \autoref{fig:pipeline_flow_chart}). These  reflected available deployment regimes: CPU-only local execution for ModernBERT models and small LLMs and hosted GPU-based inference through the institutional Data Integration Centre for larger LLMs. A directly accessible local GPU for fine-tuning small LLMs was not available.

Because development reports contained up to 900 words, 8192-token ModernBERT \cite{warner2025smarter} models were used instead of classic 512-token BERT models \cite{devlin2019bert}. Evaluated encoders were ModernBERT-base\footnote{\url{https://huggingface.co/answerdotai/ModernBERT-base}}~\cite{warner2025smarter}, ModernGBERT\_134M\footnote{\url{https://huggingface.co/LSX-UniWue/ModernGBERT_134M}}~\cite{ehrmanntraut2025moderngbert} and BioClinical-ModernBERT-base\footnote{\url{https://huggingface.co/thomas-sounack/BioClinical-ModernBERT-base}} \cite{sounack2025bioclinicalmodernbertstateoftheartlongcontext}, representing English, German, and biomedical variants with 134 to 150 million parameters.

Small LLMs included the general-purpose models Mistral 7B\footnote{\url{https://ollama.com/library/mistral:7b}} \cite{jiang2023mistral7b} and Llama 3.1 8B\footnote{\url{https://ollama.com/library/llama3.1:8b}} \cite{grattafiori2024llama}, the German LLM
Llama-3-SauerkrautLM-8B-Instruct\footnote{\url{https://huggingface.co/bartowski/Llama-3-SauerkrautLM-8b-Instruct-GGUF}}, and the medical LLMs MedLlama 2 7B\footnote{\url{https://ollama.com/library/medllama2:7b}} and BioMistral 7B\footnote{\url{https://huggingface.co/BioMistral/BioMistral-7B-GGUF}} \cite{labrak2024biomistral}. Larger LLMs comprised the general-purpose models Llama 3.3 70B\footnote{\url{https://ollama.com/library/llama3.3:70b}} \cite{grattafiori2024llama}, GPT-OSS 120B\footnote{\url{https://ollama.com/library/gpt-oss:120b}} \cite{agarwal2025gpt}, and Mistral Large 123B\footnote{\url{https://ollama.com/library/mistral-large:123b}} \cite{mistral2024large_enough}. Because most LLMs are primarily trained on English data \cite{wu2025bridge}, German reports were additionally translated to English using TranslateGemma 4B\footnote{\url{https://ollama.com/library/translategemma:4b}} \cite{finkelstein2026translategemma}.

Experiments used Python 3.12.4. ModernBERT models and small LLMs ran CPU-only on a workstation with 16 GB RAM and an Intel Core Ultra 5 Processor 235. LLM inference used Ollama\footnote{\url{https://ollama.com/}} with MXFP4 quantization for GPT-OSS 120B and Q4\_K\_M quantization for all other LLMs. Larger LLMs were provided as shared endpoints  by the institutional Data Integration Centre. Therefore, their run times reflect observed endpoint response times rather than standardized hardware benchmark results. 

\subsection{Fine-Tuning and Prompting}

ModernBERT models were fine-tuned on development reports using PyTorch 2.10.0 with a stratified 90/10 training-validation split, 10 epochs, learning rate $4\cdot 10^{-5}$, weight decay 0.01, warmup ratio 0.06, and batch size 4. Separate configurations were trained on original German and English-translated reports. The checkpoint matching the test-report language was used for evaluation.

LLMs were prompted to output the numeric class label. Temperature was 0 to minimize randomness.  All other parameters were set to default Ollama settings. Identical prompts were used for all LLMs, with German prompts for original German and English prompts for English-translated internal and CT-RATE reports. 

Five prompting techniques were evaluated: zero-shot \cite{boonstra2025prompt} (cf. Supplementary Figure S1), system~\cite{boonstra2025prompt} (cf. Supplementary Figure S2), rule-guided  \cite{boonstra2025prompt} (cf. Supplementary Figure S3), few-shot \cite{boonstra2025prompt} with one random example per class (cf. Supplementary Figure S4), and  two-step querying findings and impressions separately and deriving the label from the answer combination (cf. Supplementary Figure S5). Postprocessing accepted outputs if exactly one valid class label could be extracted. Otherwise, they were counted as failed. 

\subsection{Performance Evaluation and Statistical Analysis}

The best configuration per model category was selected by development-set macro F1. For ModernBERT models, selection used the 10\% validation split ($n = 100$) from the development set. For LLMs, which were not fine-tuned, prompting and model configurations were selected on the full development set ($n = 1000$). Selected configurations were evaluated on the in-distribution, temporal holdout, and external test sets.

Metrics included class-wise F1, macro F1, accuracy, and LLM output-format failure rate.  95\% confidence intervals were calculated with stratified bootstrapping using 10~000 resamples. Pairwise macro-F1 differences were tested with paired bootstrap tests \cite{efron1992bootstrap} with 10~000 iterations and Holm-Bonferroni correction \cite{holm1979simple} across the nine model-pair comparisons. Corrected $p < 0.05$ was considered statistically significant. Confusion matrices and qualitative error analyses were also performed. Analyses were conducted by F.W. in Python using numpy 2.4.4 and scikit-learn 1.8.0. 

\section{Results}
\subsection{Data}

The internal data comprised 2000 reports from unique patients (median age 64.34; IQR [55.75, 72.93]) with balanced sex distribution (46.8\% female). Age and sex distributions were comparable across internal splits. Reports were authored by 205 radiologists, of whom 16 in the internal in-distribution and 17 in the temporal holdout set were not represented in the development set. The external dataset comprised 1000 English CT-RATE reports from unique patients (median age 47.00; IQR [34.00, 62.00]) with slight male predominance (42.3\% female). 

\begin{figure}[ht]
    \centering
    \includegraphics[width=0.75\linewidth]{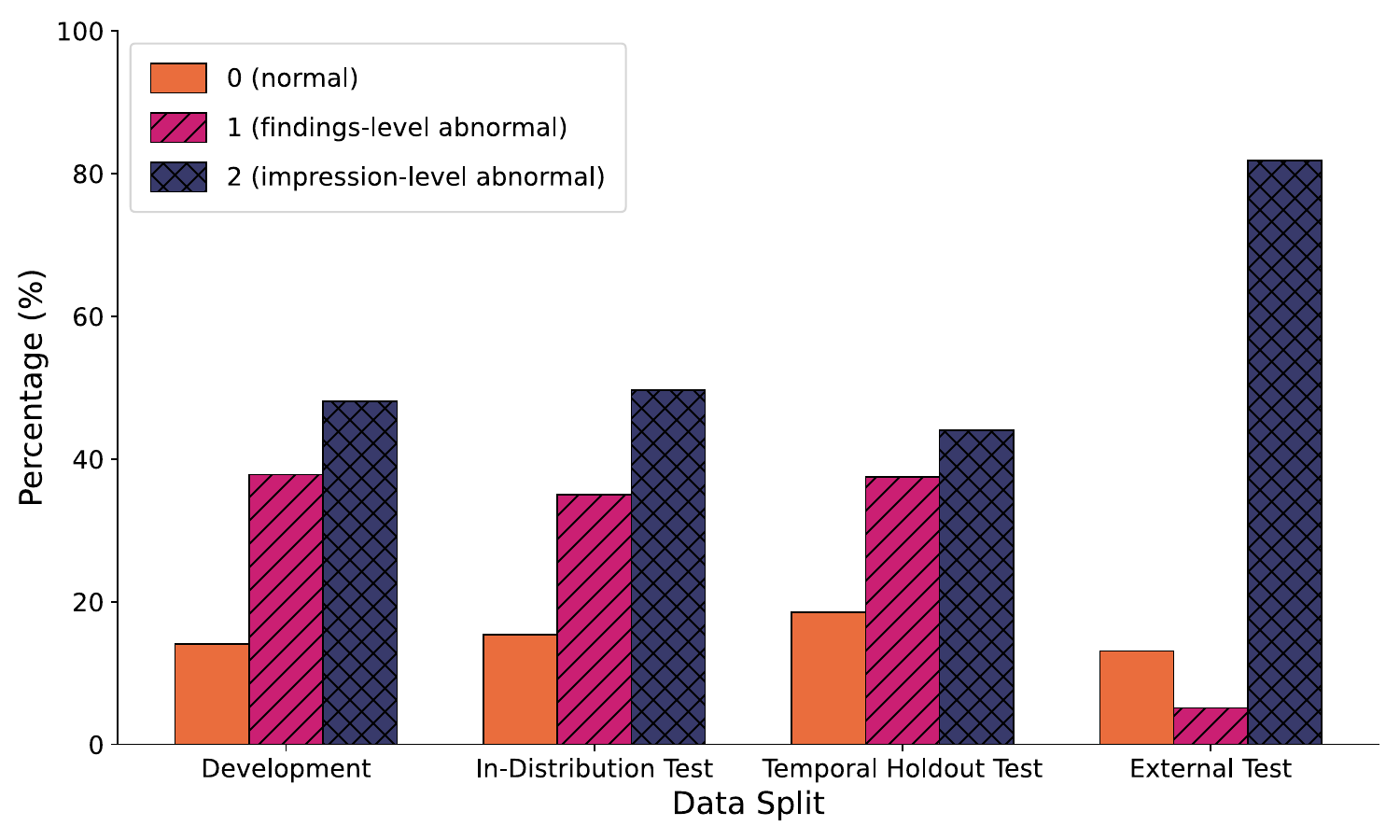}
    \caption{Label distributions across data splits. Bar plots show the relative distribution of normal (class 0), findings-level abnormal (class 1), and impression-level abnormal reports (class 2) across the development set, internal in-distribution test set, internal temporal holdout test set, and external test set.}
    \label{fig:label_dist}
\end{figure}

Internal class distributions were 15.05\% (301/2000) for class 0, 36.65\% (733/2000) for class 1 and 48.3\% (966/2000) for class 2, and were comparable across all internal splits. In contrast, the relative frequency of impression-level abnormal reports was substantially higher in the external data, with class 0 accounting for 13.1\% (131/1000), class 1 for 5.1\% (51/1000), and class 2 for 81.8\% (818/1000), reflecting differences in institutional reporting practices. Label distributions are visualized in \autoref{fig:label_dist}.

\subsection{Quantitative Results}

On the development set, fine-tuned ModernBERT models and GPT-OSS 120B performed best, whereas small LLMs were less stable and obtained lower macro F1. Impression-level abnormal reports (class 2) were classified most reliably across model families, while normal (class 0) and findings-level abnormal reports (class 1) were more challenging. Prompting strategy and German-to-English translation affected LLM performance in a model-dependent manner.  

ModernBERT-based models achieved macro F1 between 0.89 and 0.96 and accuracy between 0.90 and 0.97 (cf. \autoref{tab:bert_comparison}).  BioClinical-ModernBERT-base performed best, reaching macro F1 0.96 and accuracy 0.97 on both German and English-translated reports, with balanced class-wise F1 scores of 0.94, 0.96, and 0.99 for classes 0 to 2. ModernGBERT\_134M trained on German reports ranked second, with macro F1 0.95 and accuracy 0.96. A learning-curve analysis of BioClinical-ModernBERT-base showed improved performance with increasing training data (cf. Supplementary Table S1).

\begin{table}[ht!]
\caption{Performance of Fine-Tuned ModernBERT Models on the Development Set Validation Split}
\label{tab:bert_comparison}

\resizebox{\textwidth}{!}{%
\begin{tabular}{lcc@{~}cc@{~}cc@{~}cc@{~}cc@{~}c}
\hline
\multicolumn{1}{l}{\textbf{Model}} & \textbf{Lg} &
\multicolumn{2}{c}{\textbf{F1 (Class 0)}} &
\multicolumn{2}{c}{\textbf{F1 (Class 1)}} &
\multicolumn{2}{c}{\textbf{F1 (Class 2)}} &
\multicolumn{2}{c}{\textbf{Macro F1}} & \multicolumn{2}{c}{\textbf{Accuracy}} \\\hline
\multirow{2}{*}{\footnotesize{\shortstack[l]{Modern-\\BERT-base}}} 
& ge & \underline{0.91} & \footnotesize{[0.81, 1.00]} & \underline{0.90} & \footnotesize{[0.81, 0.96]} & \underline{0.96} & \footnotesize{[0.92, 0.99]} & \underline{0.92} & \footnotesize{[0.86, 0.98]} & \underline{0.93} & \footnotesize{[0.88, 0.97]}\\
&en & 0.88 & \footnotesize{[0.79, 0.97]} & 0.85 & \footnotesize{[0.73, 0.93]} & 0.94 & \footnotesize{[0.90, 0.98]} & 0.89 & \footnotesize{[0.83, 0.95]} & 0.90 & \footnotesize{[0.84, 0.95]}\\
\hline
\multirow{2}{*}{\footnotesize{\shortstack[l]{Modern-\\GBERT\_134M}}} 
& ge & \underline{\textbf{0.94}} & \footnotesize{[0.86, 1.00]} & \underline{0.95} & \footnotesize{[0.89, 0.99]} & \underline{0.98} & \footnotesize{[0.95, 1.00]} & \underline{0.95} & \footnotesize{[0.91, 0.99]} & \underline{0.96} & \footnotesize{[0.92, 0.99]}\\
& en & 0.86 & \footnotesize{[0.75, 0.97]} & 0.87 & \footnotesize{[0.77, 0.94]} & 0.94 & \footnotesize{[0.89, 0.98]} & 0.89 & \footnotesize{[0.82, 0.95]} & 0.90 & \footnotesize{[0.84, 0.95]}\\
\hline
\multirow{2}{*}{\footnotesize{\shortstack[l]{BioClinical-Modern-\\BERT-base}}} 
& ge & \underline{\textbf{0.94}} & \footnotesize{[0.86, 1.00]} & \underline{\textbf{0.96}} & \footnotesize{[0.90, 1.00]} & \underline{\textbf{0.99}} & \footnotesize{[0.97, 1.00]} & \underline{\textbf{0.96}} & \footnotesize{[0.92, 1.00]} & \underline{\textbf{0.97}} & \footnotesize{[0.93, 1.00]} \\
&en & \underline{\textbf{0.94}} & \footnotesize{[0.86, 1.00]} & \underline{\textbf{0.96}} & \footnotesize{[0.90, 1.00]} & \underline{\textbf{0.99}}  & \footnotesize{[0.97, 1.00]} & \underline{\textbf{0.96}} & \footnotesize{[0.92, 1.00]} & \underline{\textbf{0.97}} & \footnotesize{[0.93, 1.00]}\\\hline
\end{tabular}
}
\vspace{0.5em}
\footnotesize

\textit{Note.-} Data are performance metrics on the 10\% validation split of the development data after fine-tuning on the remaining 90\% of the original German or English-translated internal thoracic CT reports from the development set. Metrics include class-wise F1, macro F1, and accuracy. Values in brackets are 95\% confidence intervals. For each model, the best value per metric is underlined, and the overall best value across all configurations is shown in bold.

Lg = input and fine-tuning language; ge = German; en = English.
\end{table}

Small LLMs achieved macro F1 scores between 0.01 and 0.67 (cf. \autoref{tab:small_llm_comparison}). Prompting strategy had a strong influence, but no single strategy was optimal across all models. Two-step prompting was most consistently beneficial, yielding the best results for Mistral 7B, Llama 3.1 8B, Med\-LLaMA~2~7B, and BioMistral 7B. Few-shot prompting often reduced performance and increased output-format failures. System and rule-guided prompting showed no consistent effect. The best small-LLM configuration was Llama 3.1 8B with two-step prompting on German reports, achieving macro F1 0.67 and accuracy 0.70.

\begin{table}[ht!]
\caption{Performance of Small Language Models on the Development Set}
\label{tab:small_llm_comparison}
\begin{center}
\resizebox{0.96\textwidth}{!}{%
\begin{tabular}{cccc@{~}cc@{~}cc@{~}cc@{~}cc@{~}cc@{~}c}
\hline
\multicolumn{1}{c}{\textbf{Model}} & \textbf{Prompt} & \textbf{Lg} &
\multicolumn{2}{c}{\textbf{F1 (Class 0)}} &
\multicolumn{2}{c}{\textbf{F1 (Class 1)}} &
\multicolumn{2}{c}{\textbf{F1 (Class 2)}} &
\multicolumn{2}{c}{\textbf{Macro F1}} & \multicolumn{2}{c}{\textbf{Accuracy}} & \multicolumn{2}{c}{\textbf{Fail Rate}}\\\hline
\multirow{10}{*}{\rotatebox{90}{Mistral 7B}} & \multirow{2}{*}{0-shot} & ge & 0.39  & \footnotesize{[0.33, 0.45]} & 0.40 & \footnotesize{[0.35, 0.44]} & 0.73 & \footnotesize{[0.71, 0.76]} & 0.51 & \footnotesize{[0.48, 0.54]} & 0.57 & \footnotesize{[0.55, 0.60]} & 0.00 & \footnotesize{[0.00, 0.00]}\\
&& en & 0.43 & \footnotesize{[0.36, 0.50]} & 0.58 & \footnotesize{[0.54, 0.61]} & 0.68 & \footnotesize{[0.65, 0.72]} & 0.57 & \footnotesize{[0.53, 0.60]} & 0.60 & \footnotesize{[0.57, 0.64]} & 0.00 & \footnotesize{[0.00, 0.00]}\\
& \multirow{2}{*}{system} & ge & 0.40 & \footnotesize{[0.35, 0.44]} & 0.32 & \footnotesize{[0.27, 0.37]} & 0.72 & \footnotesize{[0.69, 0.74]} & 0.48 & \footnotesize{[0.45, 0.51]} & 0.53 & \footnotesize{[0.50, 0.56]} & 0.00 & \footnotesize{[0.00, 0.00]}\\
&& en & 0.25 & \footnotesize{[0.16, 0.34]} & \underline{0.66} & \footnotesize{[0.63, 0.69]} & 0.77 & \footnotesize{[0.75, 0.80]} & 0.56 & \footnotesize{[0.53, 0.60]} & \underline{0.68} & \footnotesize{[0.66, 0.71]} & 0.00 & \footnotesize{[0.00, 0.00]}\\
& \multirow{2}{*}{rule-guided} & ge & 0.41 & \footnotesize{[0.34, 0.48]} & 0.53 & \footnotesize{[0.48, 0.57]} & 0.79 & \footnotesize{[0.77, 0.81]} & 0.58 & \footnotesize{[0.54, 0.61]} & 0.66 & \footnotesize{[0.63, 0.68]} & 0.00 & \footnotesize{[0.00, 0.00]}\\
&& en & \underline{0.53} & \footnotesize{[0.49, 0.57]} & 0.53 & \footnotesize{[0.49, 0.57]} & 0.77 & \footnotesize{[0.74, 0.80]} & 0.61 & \footnotesize{[0.58, 0.64]} & 0.63 & \footnotesize{[0.60, 0.66]} & 0.00 & \footnotesize{[0.00, 0.00]}\\
& \multirow{2}{*}{3-shot} & ge & 0.31 & \footnotesize{[0.25, 0.37]} & 0.38 & \footnotesize{[0.34, 0.42]} & 0.56 & \footnotesize{[0.52, 0.60]} & 0.42 & \footnotesize{[0.39, 0.45]} & 0.44 & \footnotesize{[0.41, 0.47]} & 0.06 & \footnotesize{[0.04, 0.07]}\\
&& en & 0.38 & \footnotesize{[0.33, 0.43]} & 0.42 & \footnotesize{[0.38, 0.46]} & 0.54 & \footnotesize{[0.50, 0.58]} & 0.45 & \footnotesize{[0.41, 0.48]} & 0.46 & \footnotesize{[0.43, 0.49]} & 0.01 & \footnotesize{[0.00, 0.01]}\\
& \multirow{2}{*}{2-step} & ge & 0.50 & \footnotesize{[0.45, 0.54]} & 0.53 & \footnotesize{[0.48, 0.57]} & \underline{0.80} & \footnotesize{[0.78, 0.83]} & 0.61 & \footnotesize{[0.58, 0.64]} & 0.65 & \footnotesize{[0.62, 0.68]} & 0.00 & \footnotesize{[0.00, 0.00]}\\
&& en & 0.52 & \footnotesize{[0.49, 0.55]} & 0.53 & \footnotesize{[0.49, 0.58]} & \underline{0.80} & \footnotesize{[0.77, 0.83]} & \underline{0.62} & \footnotesize{[0.59, 0.64]} & 0.64 & \footnotesize{[0.61, 0.67]} & 0.00 & \footnotesize{[0.00, 0.00]}\\\hline
\multirow{10}{*}{\rotatebox{90}{Llama 3.1 8B}} & \multirow{2}{*}{0-shot} & ge & 0.51 & \footnotesize{[0.44, 0.57]} & 0.36 & \footnotesize{[0.30, 0.41]} & 0.77 & \footnotesize{[0.76, 0.79]} & 0.55 & \footnotesize{[0.51, 0.58]} & 0.63 & \footnotesize{[0.61, 0.65]} & 0.00 & \footnotesize{[0.00, 0.00]}\\
&& en & 0.47 & \footnotesize{[0.42, 0.52]} & 0.51 & \footnotesize{[0.46, 0.56]} & 0.84 & \footnotesize{[0.82, 0.86]} & 0.61 & \footnotesize{[0.58, 0.64]} & 0.67 & \footnotesize{[0.65, 0.70]} & 0.00 & \footnotesize{[0.00, 0.00]}\\
& \multirow{2}{*}{system} & ge & 0.11 & \footnotesize{[0.04, 0.18]} & 0.72 & \footnotesize{[0.69, 0.74]} & 0.83 & \footnotesize{[0.81, 0.86]} & 0.55 & \footnotesize{[0.52, 0.58]} & 0.72 & \footnotesize{[0.70, 0.75]} & 0.00 & \footnotesize{[0.00, 0.00]}\\
&& en & 0.33 & \footnotesize{[0.23, 0.42]} & \underline{\textbf{0.73}} & \footnotesize{[0.70, 0.76]} & 0.84 & \footnotesize{[0.82, 0.86]} & 0.63 & \footnotesize{[0.60, 0.67]} & \underline{\textbf{0.75}} & \footnotesize{[0.73, 0.77]} & 0.00 & \footnotesize{[0.00, 0.00]}\\
& \multirow{2}{*}{rule-guided} & ge & 0.00 & \footnotesize{[0.00, 0.00]} & 0.00 & \footnotesize{[0.00, 0.00]} & 0.65 & \footnotesize{[0.65, 0.65]} & 0.22 & \footnotesize{[0.22, 0.22]} & 0.48 & \footnotesize{[0.48, 0.48]} & 0.00 & \footnotesize{[0.00, 0.00]}\\
&& en & \underline{\textbf{0.60}} & \footnotesize{[0.53, 0.67]} & 0.31 & \footnotesize{[0.26, 0.37]} & 0.74 & \footnotesize{[0.73, 0.75]} & 0.55 & \footnotesize{[0.52, 0.59]} & 0.62 & \footnotesize{[0.60, 0.64]} & 0.00 & \footnotesize{[0.00, 0.00]}\\
& \multirow{2}{*}{3-shot} & ge & 0.33 & \footnotesize{[0.27, 0.40]} & 0.38 & \footnotesize{[0.33, 0.42]} & 0.64 & \footnotesize{[0.61, 0.67]} & 0.45 & \footnotesize{[0.42, 0.48]} & 0.51 & \footnotesize{[0.48, 0.53]} & 0.03 & \footnotesize{[0.02, 0.04]}\\
&& en & 0.13 & \footnotesize{[0.06, 0.21]} & 0.54 & \footnotesize{[0.52, 0.57]} & 0.56 & \footnotesize{[0.52, 0.60]} & 0.41 & \footnotesize{[0.38, 0.45]} & 0.52 & \footnotesize{[0.49, 0.55]} & 0.00 & \footnotesize{[0.00, 0.00]}\\
& \multirow{2}{*}{2-step} & ge & 0.56 & \footnotesize{[0.53, 0.59]} & 0.58 & \footnotesize{[0.54, 0.63]} & \underline{\textbf{0.86}} & \footnotesize{[0.83, 0.88]} & \underline{\textbf{0.67}} & \footnotesize{[0.64, 0.69]} & 0.70 & \footnotesize{[0.67, 0.72]} & 0.00 & \footnotesize{[0.00, 0.00]}\\
&& en & 0.55 & \footnotesize{[0.52, 0.58]} & 0.57 & \footnotesize{[0.53, 0.62]} & 0.82 & \footnotesize{[0.79, 0.85]} & 0.65 & \footnotesize{[0.62, 0.68]} & 0.67 & \footnotesize{[0.64, 0.70]} & 0.00 & \footnotesize{[0.00, 0.00]}\\\hline
\multirow{10}{*}{\rotatebox{90}{\shortstack[l]{Llama-3-
Sauerkraut-\\LM-8B-Instruct}}} & \multirow{2}{*}{0-shot} & ge & 0.44 & \footnotesize{[0.40, 0.48]} & 0.40 & \footnotesize{[0.36, 0.44]} & 0.50 & \footnotesize{[0.45, 0.55]} & 0.45 & \footnotesize{[0.42, 0.48]} & 0.44 & \footnotesize{[0.41, 0.47]} & 0.00 & \footnotesize{[0.00, 0.00]}\\
&& en & 0.17 & \footnotesize{[0.09, 0.25]} & \underline{0.69} & \footnotesize{[0.67, 0.72]} & \underline{0.78} & \footnotesize{[0.75, 0.81]} & 0.55 & \footnotesize{[0.51, 0.58]} & \underline{0.69} & \footnotesize{[0.67, 0.72]} & 0.00 & \footnotesize{[0.00, 0.00]}\\
& \multirow{2}{*}{system} & ge & 0.12 & \footnotesize{[0.05, 0.19]} & 0.63 & \footnotesize{[0.61, 0.66]} & 0.70 & \footnotesize{[0.67, 0.74]} & 0.48 & \footnotesize{[0.45, 0.51]} & 0.62 & \footnotesize{[0.60, 0.65]} & 0.00 & \footnotesize{[0.00, 0.00]}\\
&& en & 0.04 & \footnotesize{[0.00, 0.09]} & 0.41 & \footnotesize{[0.36, 0.45]} & 0.71 & \footnotesize{[0.70, 0.73]} & 0.39 & \footnotesize{[0.36, 0.41]} & 0.57 & \footnotesize{[0.56, 0.60]} & 0.00 & \footnotesize{[0.00, 0.00]}\\
& \multirow{2}{*}{rule-guided} & ge & \underline{0.50} & \footnotesize{[0.44, 0.56]} & 0.42 & \footnotesize{[0.36, 0.47]} & \underline{0.78} & \footnotesize{[0.76, 0.79]} & \underline{0.57} & \footnotesize{[0.53, 0.60]} & 0.64 & \footnotesize{[0.62, 0.66]} & 0.00 & \footnotesize{[0.00, 0.00]}\\
&& en & 0.36 & \footnotesize{[0.27, 0.45]} & 0.25 & \footnotesize{[0.20, 0.30]} & 0.69 & \footnotesize{[0.68, 0.70]} & 0.43 & \footnotesize{[0.40, 0.47]} & 0.56 & \footnotesize{[0.55, 0.58]} & 0.00 & \footnotesize{[0.00, 0.00]}\\
& \multirow{2}{*}{3-shot} & ge & 0.10 & \footnotesize{[0.04, 0.15]} & 0.21 & \footnotesize{[0.17, 0.26]} & 0.24 & \footnotesize{[0.19, 0.28]} & 0.18 & \footnotesize{[0.15, 0.21]} & 0.14 & \footnotesize{[0.12, 0.16]} & 0.68 & \footnotesize{[0.65, 0.70]}\\
&& en & 0.14 & \footnotesize{[0.08, 0.21]} & 0.44 & \footnotesize{[0.40, 0.47]} & 0.23 & \footnotesize{[0.19, 0.27]} & 0.27 & \footnotesize{[0.24, 0.30]} & 0.26 & \footnotesize{[0.24, 0.29]} & 0.34 & \footnotesize{[0.32, 0.37]}\\
& \multirow{2}{*}{2-step} & ge & 0.25 & \footnotesize{[0.17, 0.33]} & 0.19 & \footnotesize{[0.14, 0.24]} & 0.69 & \footnotesize{[0.68, 0.70]} & 0.38 & \footnotesize{[0.35, 0.41]} & 0.54 & \footnotesize{[0.52, 0.56]} & 0.00 & \footnotesize{[0.00, 0.00]}\\
&& en & 0.37 & \footnotesize{[0.30, 0.45]} & 0.26 & \footnotesize{[0.21, 0.31]} & 0.74 & \footnotesize{[0.73, 0.76]} & 0.46 & \footnotesize{[0.42, 0.49]} & 0.58 & \footnotesize{[0.56, 0.60]} & 0.00 & \footnotesize{[0.00, 0.00]}\\\hline
\multirow{10}{*}{\rotatebox{90}{MedLlama 2 7B}} & \multirow{2}{*}{0-shot} & ge & 0.26 & \footnotesize{[0.20, 0.31]} & 0.08 & \footnotesize{[0.05, 0.11]} & 0.47 & \footnotesize{[0.43, 0.51]} & 0.27 & \footnotesize{[0.24, 0.30]} & 0.25 & \footnotesize{[0.23, 0.28]} & 0.40 & \footnotesize{[0.37, 0.43]}\\
&& en & 0.30 & \footnotesize{[0.26, 0.34]} & 0.16 & \footnotesize{[0.11, 0.20]} & 0.58 & \footnotesize{[0.54, 0.61]} & 0.34 & \footnotesize{[0.32, 0.37]} & 0.38 & \footnotesize{[0.35, 0.41]} & 0.09 & \footnotesize{[0.07, 0.11]}\\
& \multirow{2}{*}{system} & ge & 0.00 & \footnotesize{[0.00, 0.00]} & 0.02 & \footnotesize{[0.00, 0.04]} & 0.02 & \footnotesize{[0.01, 0.04]} & 0.01 & \footnotesize{[0.01, 0.02]} & 0.01 & \footnotesize{[0.00, 0.01]} & 0.97 & \footnotesize{[0.96, 0.98]}\\
&& en & 0.29 & \footnotesize{[0.24, 0.34]} & 0.15 & \footnotesize{[0.11, 0.19]} & 0.45 & \footnotesize{[0.40, 0.49]} & 0.30 & \footnotesize{[0.27, 0.33]} & 0.26 & \footnotesize{[0.24, 0.29]} & 0.33 & \footnotesize{[0.30, 0.36]}\\
& \multirow{2}{*}{rule-guided} & ge & 0.32 & \footnotesize{[0.26, 0.38]} & 0.36 & \footnotesize{[0.31, 0.40]} & 0.57 & \footnotesize{[0.53, 0.61]} & 0.42 & \footnotesize{[0.38, 0.45]} & 0.41 & \footnotesize{[0.38, 0.43]} & 0.19 & \footnotesize{[0.17, 0.22]}\\
&& en & 0.32 & \footnotesize{[0.27, 0.36]} & 0.08 & \footnotesize{[0.05, 0.12]} & \underline{0.65} & \footnotesize{[0.62, 0.67]} & 0.35 & \footnotesize{[0.32, 0.37]} & 0.45 & \footnotesize{[0.43, 0.47]} & 0.01 & \footnotesize{[0.01, 0.02]}\\
& \multirow{2}{*}{3-shot} & ge & 0.17 & \footnotesize{[0.11, 0.23]} & 0.11 & \footnotesize{[0.08, 0.16]} & 0.24 & \footnotesize{[0.20, 0.28]} & 0.17 & \footnotesize{[0.15, 0.20]} & 0.12 & \footnotesize{[0.10, 0.14]} & 0.64  & \footnotesize{[0.61, 0.67]}\\
&& en & 0.23 & \footnotesize{[0.18, 0.28]} & 0.14 & \footnotesize{[0.10, 0.19]} & 0.29 & \footnotesize{[0.25, 0.33]} & 0.22 & \footnotesize{[0.19, 0.25]} & 0.17 & \footnotesize{[0.15, 0.20]} & 0.46 & \footnotesize{[0.43, 0.49]}\\
& \multirow{2}{*}{2-step} & ge & 0.00 & \footnotesize{[0.00, 0.00]} & \underline{0.54} & \footnotesize{[0.51, 0.56]} & 0.40 & \footnotesize{[0.35, 0.44]} & 0.31 & \footnotesize{[0.29, 0.33]} & 0.45 & \footnotesize{[0.42, 0.47]} & 0.00 & \footnotesize{[0.00, 0.00]}\\
&& en & \underline{0.40} & \footnotesize{[0.35, 0.45]} & 0.52 & \footnotesize{[0.49, 0.56]} & 0.55 & \footnotesize{[0.50, 0.59]} & \underline{0.49} & \footnotesize{[0.46, 0.52]} & \underline{0.50} & \footnotesize{[0.47, 0.53]} & 0.00 & \footnotesize{[0.00, 0.00]}\\\hline
\multirow{10}{*}{\rotatebox{90}{BioMistral 7B}} & \multirow{2}{*}{0-shot} & ge & 0.19 & \footnotesize{[0.13, 0.24]} & 0.36 & \footnotesize{[0.32, 0.40]} & 0.00 & \footnotesize{[0.00, 0.01]} & 0.18 & \footnotesize{[0.16, 0.21]} & 0.18 & \footnotesize{[0.16, 0.21]} & 0.34 & \footnotesize{[0.31, 0.37]}\\
&& en & \underline{0.28} & \footnotesize{[0.24, 0.31]} & 0.12 & \footnotesize{[0.09, 0.16]} & 0.45 & \footnotesize{[0.41, 0.50]} & 0.28 & \footnotesize{[0.26, 0.31]} & 0.28 & \footnotesize{[0.26, 0.31]} & 0.13 & \footnotesize{[0.11, 0.16]}\\
& \multirow{2}{*}{system} & ge & 0.03 & \footnotesize{[0.00, 0.06]} & 0.54 & \footnotesize{[0.53, 0.55]} & 0.02 & \footnotesize{[0.00, 0.04]} & 0.20 & \footnotesize{[0.18, 0.21]} & 0.37 & \footnotesize{[0.36, 0.38]} & 0.03 & \footnotesize{[0.02, 0.04]}\\
&& en & 0.11 & \footnotesize{[0.05, 0.18]} & 0.01 & \footnotesize{[0.00, 0.02]} & 0.65 & \footnotesize{[0.64, 0.66]} & 0.25 & \footnotesize{[0.23, 0.28]} & 0.48 & \footnotesize{[0.47, 0.49]} & 0.00 & \footnotesize{[0.00, 0.00]}\\
& \multirow{2}{*}{rule-guided} & ge & 0.07 & \footnotesize{[0.02, 0.13]} & 0.33 & \footnotesize{[0.29, 0.37]} & 0.01 & \footnotesize{[0.00, 0.02]} & 0.14 & \footnotesize{[0.12, 0.16]} & 0.14 & \footnotesize{[0.12, 0.16]} & 0.54 & \footnotesize{[0.51, 0.57]}\\
&& en & 0.00 & \footnotesize{[0.00, 0.00]} & \underline{0.55} & \footnotesize{[0.54, 0.56]} & 0.13 & \footnotesize{[0.09, 0.17]} & 0.23 & \footnotesize{[0.21, 0.24]} & 0.40 & \footnotesize{[0.38, 0.41]} & 0.01 & \footnotesize{[0.00, 0.01]}\\
& \multirow{2}{*}{3-shot} & ge & 0.12 & \footnotesize{[0.06, 0.19]} & 0.17 & \footnotesize{[0.12, 0.21]} & 0.07 & \footnotesize{[0.04, 0.11]} & 0.12 & \footnotesize{[0.09, 0.15]} & 0.07 & \footnotesize{[0.06, 0.09]} & 0.78 & \footnotesize{[0.75, 0.80]}\\
&& en & \underline{0.28} & \footnotesize{[0.24, 0.32]} & 0.04 & \footnotesize{[0.02, 0.07]} & 0.22 & \footnotesize{[0.18, 0.27]} & 0.18 & \footnotesize{[0.16, 0.20]} & 0.15 & \footnotesize{[0.13, 0.17]} & 0.47 & \footnotesize{[0.44, 0.50]}\\
& \multirow{2}{*}{2-step} & ge & 0.00 & \footnotesize{[0.00, 0.00]} & 0.00 & \footnotesize{[0.00, 0.00]} & 0.65 & \footnotesize{[0.65, 0.65]} & 0.22 & \footnotesize{[0.22, 0.22]} & 0.48 & \footnotesize{[0.48, 0.48]} & 0.00 & \footnotesize{[0.00, 0.00]}\\
&& en & 0.01 & \footnotesize{[0.00, 0.04]} & 0.39 & \footnotesize{[0.33, 0.44]} & \underline{0.71} & \footnotesize{[0.70, 0.73] } & \underline{0.37} & \footnotesize{[0.35, 0.39]} & \underline{0.58} & \footnotesize{[0.56, 0.60]} & 0.00 & \footnotesize{[0.00, 0.00]}\\\hline
\end{tabular}}
\end{center}
\vspace{0.5em}
\footnotesize

\textit{Note.-} Data are performance metrics for evaluated small language models across prompting strategies on the original German and English-translated internal thoracic CT reports from the development set. Metrics include class-wise F1, macro F1, accuracy, and output-format failure rate. Values in brackets are 95\% confidence intervals. For each model, the best value per metric is underlined, and the overall best value across all configurations is shown in bold.

Lg = input and prompt language; en = English; ge = German.
\end{table}

Among larger LLMs, GPT-OSS 120B performed best (cf. \autoref{tab:large_llm_comparison}). Its strongest configurations reached macro F1 0.97 and accuracy 0.97 on German reports. Its performance remained stable across prompting strategies and no output-format failures occurred. Llama 3.3 70B also performed well, reaching macro F1 and accuracy up to 0.93. Mistral Large 123B was weaker, with macro F1 at most 0.80 and substantial output-format failure rates.

\begin{table}[ht!]
\caption{Performance of Larger Language Models on the Development Set}
\label{tab:large_llm_comparison}

\resizebox{\textwidth}{!}{%
\begin{tabular}{cccc@{~}cc@{~}cc@{~}cc@{~}cc@{~}cc@{~}c}
\hline
\multicolumn{1}{c}{\textbf{Model}} & \textbf{Prompt} & \textbf{Lg} &
\multicolumn{2}{c}{\textbf{F1 (Class 0)}} &
\multicolumn{2}{c}{\textbf{F1 (Class 1)}} &
\multicolumn{2}{c}{\textbf{F1 (Class 2)}} &
\multicolumn{2}{c}{\textbf{Macro F1}} & \multicolumn{2}{c}{\textbf{Accuracy}} & \multicolumn{2}{c}{\textbf{Fail Rate}}\\\hline
\multirow{10}{*}{\rotatebox{90}{Llama 3.3 70B}} & \multirow{2}{*}{0-shot} & ge & 0.81 & \footnotesize{[0.78, 0.85]} & 0.83 & \footnotesize{[0.80, 0.86]} & 0.93 & \footnotesize{[0.91, 0.94]} & 0.86 & \footnotesize{[0.83, 0.88]} & 0.87 & \footnotesize{[0.85, 0.89]} & 0.00 & \footnotesize{[0.00, 0.00]}\\
&& en & 0.84 & \footnotesize{[0.80, 0.88]} & 0.83 & \footnotesize{[0.81, 0.86]} & 0.90 & \footnotesize{[0.88, 0.92]} & 0.86 & \footnotesize{[0.84, 0.88]} & 0.87 & \footnotesize{[0.85, 0.89]} & 0.00 & \footnotesize{[0.00, 0.00]}\\
& \multirow{2}{*}{system} & ge & 0.88 & \footnotesize{[0.85, 0.92]} & 0.90 & \footnotesize{[0.88, 0.92]} & 0.96 & \footnotesize{[0.95, 0.97]} & 0.91 & \footnotesize{[0.90, 0.93]} & \underline{0.93} & \footnotesize{[0.91, 0.94]} & 0.00 & \footnotesize{[0.00, 0.00]}\\
&& en & 0.88 & \footnotesize{[0.84, 0.92]} & 0.90 & \footnotesize{[0.88, 0.92]} & 0.95 & \footnotesize{[0.94, 0.96]} & 0.91 & \footnotesize{[0.89, 0.93]} & 0.92 & \footnotesize{[0.91, 0.94]} & 0.00 & \footnotesize{[0.00, 0.00]}\\
& \multirow{2}{*}{rule-guided} & ge & 0.73 & \footnotesize{[0.70, 0.76]} & 0.77 & \footnotesize{[0.74, 0.81]} & 0.93 & \footnotesize{[0.92, 0.95]} & 0.81 & \footnotesize{[0.79, 0.84]} & 0.84 & \footnotesize{[0.82, 0.86]} & 0.00 & \footnotesize{[0.00, 0.00]}\\
&& en & 0.87 & \footnotesize{[0.84, 0.90]} & 0.87 & \footnotesize{[0.84, 0.89]} & 0.93 & \footnotesize{[0.91, 0.94]} & 0.89 & \footnotesize{[0.87, 0.91]} & 0.90 & \footnotesize{[0.88, 0.91]} & 0.00 & \footnotesize{[0.00, 0.00]}\\
& \multirow{2}{*}{3-shot} & ge & 0.61 & \footnotesize{[0.57, 0.64]} & 0.58 & \footnotesize{[0.53, 0.62]} & 0.83 & \footnotesize{[0.81, 0.86]} & 0.67 & \footnotesize{[0.64, 0.70]} & 0.70 & \footnotesize{[0.67, 0.72]} & 0.00 & \footnotesize{[0.00, 0.00]}\\
&& en & 0.64 & \footnotesize{[0.60, 0.68]} & 0.65 & \footnotesize{[0.61, 0.69]} & 0.82 & \footnotesize{[0.79, 0.85]} & 0.70 & \footnotesize{[0.68, 0.73]} & 0.72 & \footnotesize{[0.69, 0.75]} & 0.00 & \footnotesize{[0.00, 0.00]}\\
& \multirow{2}{*}{2-step} & ge & 0.89 & \footnotesize{[0.85, 0.92]} & 0.91 & \footnotesize{[0.89, 0.93]} & \underline{0.97} & \footnotesize{[0.95, 0.98]} & 0.92 & \footnotesize{[0.90, 0.94]} & \underline{0.93} & \footnotesize{[0.92, 0.95]} & 0.00 & \footnotesize{[0.00, 0.00]}\\
&& en & \underline{0.91} & \footnotesize{[0.87, 0.94]} & \underline{0.92} & \footnotesize{[0.90, 0.94]} & 0.95 & \footnotesize{[0.94, 0.96]} & \underline{0.93} & \footnotesize{[0.91, 0.94]} & \underline{0.93} & \footnotesize{[0.92, 0.95]} & 0.00 & \footnotesize{[0.00, 0.00]}\\\hline
\multirow{10}{*}{\rotatebox{90}{GPT-OSS 120B}} & \multirow{2}{*}{0-shot} & ge & 0.93 & \footnotesize{[0.90, 0.96]} & \underline{\textbf{0.97}} & \footnotesize{[0.96, 0.98]} & \underline{\textbf{0.99}} & \footnotesize{[0.98, 0.99]} & 0.96 & \footnotesize{[0.95, 0.97]} & \underline{\textbf{0.97}} & \footnotesize{[0.96, 0.98]} & 0.00 & \footnotesize{[0.00, 0.00]}\\
&& en & 0.91 & \footnotesize{[0.88, 0.94]} & 0.93 & \footnotesize{[0.91, 0.94]} & 0.96 & \footnotesize{[0.95, 0.97]} & 0.93 & \footnotesize{[0.91, 0.95]} & 0.94 & \footnotesize{[0.92, 0.95]} & 0.00 & \footnotesize{[0.00, 0.00]}\\
& \multirow{2}{*}{system} & ge & 0.94 & \footnotesize{[0.91, 0.97]} & 0.96 & \footnotesize{[0.95, 0.97]} & 0.98 & \footnotesize{[0.98, 0.99]} & 0.96 & \footnotesize{[0.95, 0.97]} & \underline{\textbf{0.97}} & \footnotesize{[0.96, 0.98]} & 0.00 & \footnotesize{[0.00, 0.00]}\\
&& en & 0.94 & \footnotesize{[0.91, 0.97]} & 0.93 & \footnotesize{[0.91, 0.94]} & 0.96 & \footnotesize{[0.94, 0.97]} & 0.94 & \footnotesize{[0.92, 0.96]} & 0.94 & \footnotesize{[0.93, 0.96]} & 0.00 & \footnotesize{[0.00, 0.00]}\\
& \multirow{2}{*}{rule-guided} & ge & 0.93 & \footnotesize{[0.90, 0.96]} & \underline{\textbf{0.97}} & \footnotesize{[0.96, 0.99]} & \underline{\textbf{0.99}} & \footnotesize{[0.98, 0.99]} & \underline{\textbf{0.97}} & \footnotesize{[0.95, 0.98]} & \underline{\textbf{0.97}} & \footnotesize{[0.96, 0.98]} & 0.00 & \footnotesize{[0.00, 0.00]}\\
&& en & 0.94 & \footnotesize{[0.92, 0.97]} & 0.94 & \footnotesize{[0.92, 0.95]} & 0.96 & \footnotesize{[0.95, 0.98]} & 0.95  & \footnotesize{[0.93, 0.96]} & 0.95 & \footnotesize{[0.94, 0.96]} & 0.00 & \footnotesize{[0.00, 0.00]}\\
& \multirow{2}{*}{3-shot} & ge & 0.92 & \footnotesize{[0.89, 0.95]} & 0.96 & \footnotesize{[0.94, 0.97]} & 0.98 & \footnotesize{[0.97, 0.99]} & 0.95 & \footnotesize{[0.94, 0.97]} & 0.96 & \footnotesize{[0.95, 0.97]} & 0.00 & \footnotesize{[0.00, 0.00]}\\
&& en & 0.91 & \footnotesize{[0.88, 0.94]} & 0.92 & \footnotesize{[0.90, 0.94]} & 0.95 & \footnotesize{[0.94, 0.97]} & 0.93 & \footnotesize{[0.91, 0.95]} & 0.94 & \footnotesize{[0.92, 0.95]} & 0.00 & \footnotesize{[0.00, 0.00]}\\
& \multirow{2}{*}{2-step} & ge & \underline{\textbf{0.96}} & \footnotesize{[0.94, 0.98]} & 0.96 & \footnotesize{[0.94, 0.97]} & 0.98 & \footnotesize{[0.97, 0.99]} & \underline{\textbf{0.97}} & \footnotesize{[0.95, 0.98]} & \underline{\textbf{0.97}} & \footnotesize{[0.96, 0.98]} & 0.00 & \footnotesize{[0.00, 0.00]}\\
&& en & 0.95 & \footnotesize{[0.92, 0.97]} & 0.94 & \footnotesize{[0.92, 0.95]} & 0.96 & \footnotesize{[0.95, 0.97]} & 0.95 & \footnotesize{[0.93, 0.96]} & 0.95 & \footnotesize{[0.94, 0.96]} & 0.00 & \footnotesize{[0.00, 0.00]}\\\hline
\multirow{10}{*}{\rotatebox{90}{Mistral Large 123B}} & \multirow{2}{*}{0-shot} & ge & 0.60 & \footnotesize{[0.57, 0.63]} & 0.56 & \footnotesize{[0.51, 0.60]} & 0.81 & \footnotesize{[0.78, 0.84]} & 0.65 & \footnotesize{[0.63, 0.68]} & 0.65 & \footnotesize{[0.62, 0.67]} & 0.09 & \footnotesize{[0.07, 0.11]}\\
&& en & 0.58 & \footnotesize{[0.54, 0.62]} & 0.48 & \footnotesize{[0.43, 0.53]} & 0.88 & \footnotesize{[0.85, 0.90]} & 0.65 & \footnotesize{[0.62, 0.67]} & 0.67 & \footnotesize{[0.64, 0.69]} & 0.10 & \footnotesize{[0.08, 0.12]}\\
& \multirow{2}{*}{system} & ge & 0.70 & \footnotesize{[0.66, 0.75]} & 0.62 &  \footnotesize{[0.57, 0.66]} & 0.82 & \footnotesize{[0.80, 0.85]} & 0.71 & \footnotesize{[0.69, 0.74]} & 0.69 & \footnotesize{[0.66, 0.71]} & 0.13 & \footnotesize{[0.11, 0.15]}\\
&& en & 0.66 & \footnotesize{[0.61, 0.71]} & 0.56 & \footnotesize{[0.51, 0.61]} & 0.80 & \footnotesize{[0.78, 0.83]} & 0.67 & \footnotesize{[0.64, 0.70]} & 0.63 & \footnotesize{[0.60, 0.66]} & 0.20 & \footnotesize{[0.17, 0.22]}\\
& \multirow{2}{*}{rule-guided} & ge & 0.54 & \footnotesize{[0.51, 0.57]} & 0.49 & \footnotesize{[0.44, 0.54]} & 0.78 & \footnotesize{[0.75, 0.81]} & 0.60 & \footnotesize{[0.58, 0.63]} & 0.59 & \footnotesize{[0.56, 0.62]} & 0.11 & \footnotesize{[0.09, 0.13]}\\
&& en & 0.61 & \footnotesize{[0.57, 0.65]} & 0.60 & \footnotesize{[0.55, 0.64]} & 0.85 & \footnotesize{[0.82, 0.87]} & 0.68 & \footnotesize{[0.66, 0.71]} & 0.67 & \footnotesize{[0.64, 0.70]} & 0.11 & \footnotesize{[0.09, 0.13]}\\
& \multirow{2}{*}{3-shot} & ge & 0.54 & \footnotesize{[0.51, 0.57]} & 0.50 & \footnotesize{[0.45, 0.54]} & 0.74 & \footnotesize{[0.70, 0.77]} & 0.59 & \footnotesize{[0.56, 0.62]} & 0.60 & \footnotesize{[0.57, 0.62]} & 0.04 & \footnotesize{[0.03, 0.05]}\\
&& en & 0.54 & \footnotesize{[0.50, 0.58]} & 0.36 & \footnotesize{[0.31, 0.42]} & 0.80 & \footnotesize{[0.77, 0.82]} & 0.57 & \footnotesize{[0.54, 0.59]} & 0.61 & \footnotesize{[0.59, 0.64]} & 0.04 & \footnotesize{[0.03, 0.06]}\\
& \multirow{2}{*}{2-step} & ge & 0.66 & \footnotesize{[0.62, 0.70]} & 0.72 & \footnotesize{[0.68, 0.75]} & 0.86 & \footnotesize{[0.83, 0.88]} & 0.74 & \footnotesize{[0.72, 0.77]} & 0.77 & \footnotesize{[0.74, 0.79]} & 0.00 & \footnotesize{[0.00, 0.00]}\\
&& en & \underline{0.72} & \footnotesize{[0.68, 0.76]} & \underline{0.78} & \footnotesize{[0.75, 0.81]} & \underline{0.90} & \footnotesize{[0.88, 0.92]} & \underline{0.80} & \footnotesize{[0.78, 0.83]} & \underline{0.82} & \footnotesize{[0.80, 0.85]} & 0.00 & \footnotesize{[0.00, 0.00]}\\\hline
\end{tabular}}
\vspace{0.5em}
\footnotesize

\textit{Note.-} Data are performance metrics for evaluated larger language models across different prompting strategies on the original German and English-translated internal thoracic CT reports from the development set. Metrics include class-wise F1, macro F1, accuracy, and output-format failure rate. Values in brackets are 95\% confidence intervals. For each model,
the best value per metric is underlined, and the overall best value across all configurations is shown
in bold.

Lg = input and prompt language; en = English; ge = German.
\end{table}

\begin{table}[ht!]
\caption{Test-Set Performance of the Selected Model Configurations}
\label{tab:test_performance}
\resizebox{\textwidth}{!}{%
\begin{tabular}{lcccc@{~}cc@{~}cc@{~}cc@{~}cc@{~}cc@{~}c}
\hline
\multicolumn{1}{c}{\textbf{Model}} & \textbf{Prompt} & \textbf{Lg} & \textbf{Test Set} &
\multicolumn{2}{c}{\textbf{F1 (Class 0)}} &
\multicolumn{2}{c}{\textbf{F1 (Class 1)}} &
\multicolumn{2}{c}{\textbf{F1 (Class 2)}} &
\multicolumn{2}{c}{\textbf{Macro F1}} & \multicolumn{2}{c}{\textbf{Accuracy}} & \multicolumn{2}{c}{\textbf{Fail Rate}}\\\hline
\multirow{3}{*}{\footnotesize{\shortstack[l]{BioClinical-Modern-\\
BERT-base}}} && \multirow{2}{*}{ge} & internal & \underline{0.88} & \footnotesize{[0.83, 0.92]} & \underline{0.92} & \footnotesize{[0.90, 0.94]} & \underline{0.97} & \footnotesize{[0.96, 0.98]} & \underline{0.92} & \footnotesize{[0.90, 0.94]} & \underline{0.94} & \footnotesize{[0.92, 0.95]} & \textbf{0.00} & \footnotesize{[0.00, 0.00]}\\
&&& temp ho & \underline{0.92} & \footnotesize{[0.85, 0.97]} & \underline{0.92} & \footnotesize{[0.88, 0.96]} & \underline{0.95} & \footnotesize{[0.92, 0.98]} & \underline{0.93} & \footnotesize{[0.89, 0.97]} & \underline{0.94} & \footnotesize{[0.90, 0.96]} & \textbf{0.00} & \footnotesize{[0.00, 0.00]}\\
&& en & external & 0.14 & \footnotesize{[0.06, 0.22]} & 0.41 & \footnotesize{[0.37, 0.44]} & \underline{0.99} & \footnotesize{[0.98, 0.99]} & 0.51 & \footnotesize{[0.48, 0.54]} & 0.86 & \footnotesize{[0.85, 0.87]} & \textbf{0.00} & \footnotesize{[0.00, 0.00]}\\\hline
\multirow{3}{*}{\footnotesize{Llama 3.1 8B}} & \multirow{3}{*}{2-step}& \multirow{2}{*}{ge} & internal & 0.62 & \footnotesize{[0.59, 0.65]} & 0.61 & \footnotesize{[0.56, 0.66]} & 0.88 & \footnotesize{[0.86, 0.90]} & 0.70 & \footnotesize{[0.67, 0.73]} & 0.74 & \footnotesize{[0.71, 0.76]} & \textbf{0.00} & \footnotesize{[0.00, 0.00]}\\
&&& temp ho & 0.70 & \footnotesize{[0.63, 0.77]} & 0.69 & \footnotesize{[0.60, 0.77]} & 0.87 & \footnotesize{[0.81, 0.92]} & 0.75 & \footnotesize{[0.70, 0.81]} & 0.77 & \footnotesize{[0.71, 0.82]} & \textbf{0.00} & \footnotesize{[0.00, 0.00]}\\
&& en & external & \underline{0.96} & \footnotesize{[0.93, 0.98]} & \underline{0.45} & \footnotesize{[0.41, 0.50]} & 0.91 & \footnotesize{[0.90, 0.93]} & \underline{0.77} & \footnotesize{[0.75, 0.80]} & \underline{0.87} & \footnotesize{[0.85, 0.89]} & \textbf{0.00} & \footnotesize{[0.00, 0.00]}\\\hline
\multirow{3}{*}{\footnotesize{GPT-OSS 120B}} & \multirow{3}{*}{rule-guided}& \multirow{2}{*}{ge} & internal & \textbf{0.94} & \footnotesize{[0.91, 0.96]} & \textbf{0.96} & \footnotesize{[0.95, 0.98]} & \textbf{0.99} & \footnotesize{[0.98, 0.99]} & \textbf{0.96}$^*$ & \footnotesize{[0.95, 0.98]} & \textbf{0.97} & \footnotesize{[0.96, 0.98]} & \textbf{0.00} & \footnotesize{[0.00, 0.00]}\\
&&& temp ho & \textbf{0.99} & \footnotesize{[0.96, 1.00]} & \textbf{0.99} & \footnotesize{[0.98, 1.00]} & \textbf{0.99} & \footnotesize{[0.97, 1.00]} & \textbf{0.99}$^*$ & \footnotesize{[0.97, 1.00]} & \textbf{0.99} & \footnotesize{[0.97, 1.00]} & \textbf{0.00} & \footnotesize{[0.00, 0.00]}\\
&& en & external & \textbf{1.00} & \footnotesize{[1.00, 1.00]} & \textbf{0.93} & \footnotesize{[0.88, 0.98]} & \textbf{1.00} & \footnotesize{[0.99, 1.00]} & \textbf{0.98}$^*$ & \footnotesize{[0.96, 0.99]} & \textbf{0.99} & \footnotesize{[0.99, 1.00]} & \textbf{0.00} & \footnotesize{[0.00, 0.00]}\\\hline
\end{tabular}}
\vspace{0.5em}
\footnotesize

\textit{Note.-} Data are test-set performance metrics for the selected best-performing ModernBERT-based model, small, and larger language model configurations for thoracic CT report classification. The selected configurations were evaluated on the internal in-distribution, internal temporal holdout, and external test sets. Metrics include class-wise F1, macro-averaged F1, accuracy, and output-format failure rate. Values in brackets are 95\% confidence intervals. For each test set, the best value per metric is highlighted in bold and the second best one is underlined. Asterisks indicate significant difference ($p <$ 0.05) compared with the second-best-performing model on the respective test set.

Lg = input and fine-tuning/ prompt language; en = English; ge = German; temp ho = temporal holdout.
\end{table}

The best configurations per model category were BioClinical-ModernBERT-base, Llama 3.1 8B with two-step prompting, and GPT-OSS 120B with rule-guided prompting. They were subsequently evaluated on the three test sets (cf. \autoref{tab:test_performance}). Test-set results confirmed the trends observed during development. GPT-OSS 120B performed best across all test sets, with macro F1 0.96 on the in-distribution, 0.99 on the temporal holdout, and 0.98 on the external set, closely matching its development performance. BioClinical-ModernBERT-base remained strong internally, with macro F1 0.92 and 0.93 on the in-distribution and temporal holdout set, respectively, but decreased to macro F1 0.51 on the external set. Llama 3.1 8B reached macro F1 0.70 and 0.75 on the in-distribution and temporal holdout set, respectively, and generalized better than BioClinical-ModernBERT-base to the external data with macro F1 0.77. 

Paired bootstrap testing with Holm-Bonferroni correction (cf. Supplementary Table S2) confirmed that GPT-OSS 120B significantly outperformed the second-best model on all test sets. BioClinical-ModernBERT-base significantly outperformed Llama 3.1 8B on the internal in-distribution and  temporal holdout test sets whereas Llama 3.1 8B outperformed BioClinical-ModernBERT-base on the external test set. No output-format failures occurred during testing.

\begin{figure}[ht]
    \centering
    \includegraphics[width=0.75\linewidth]{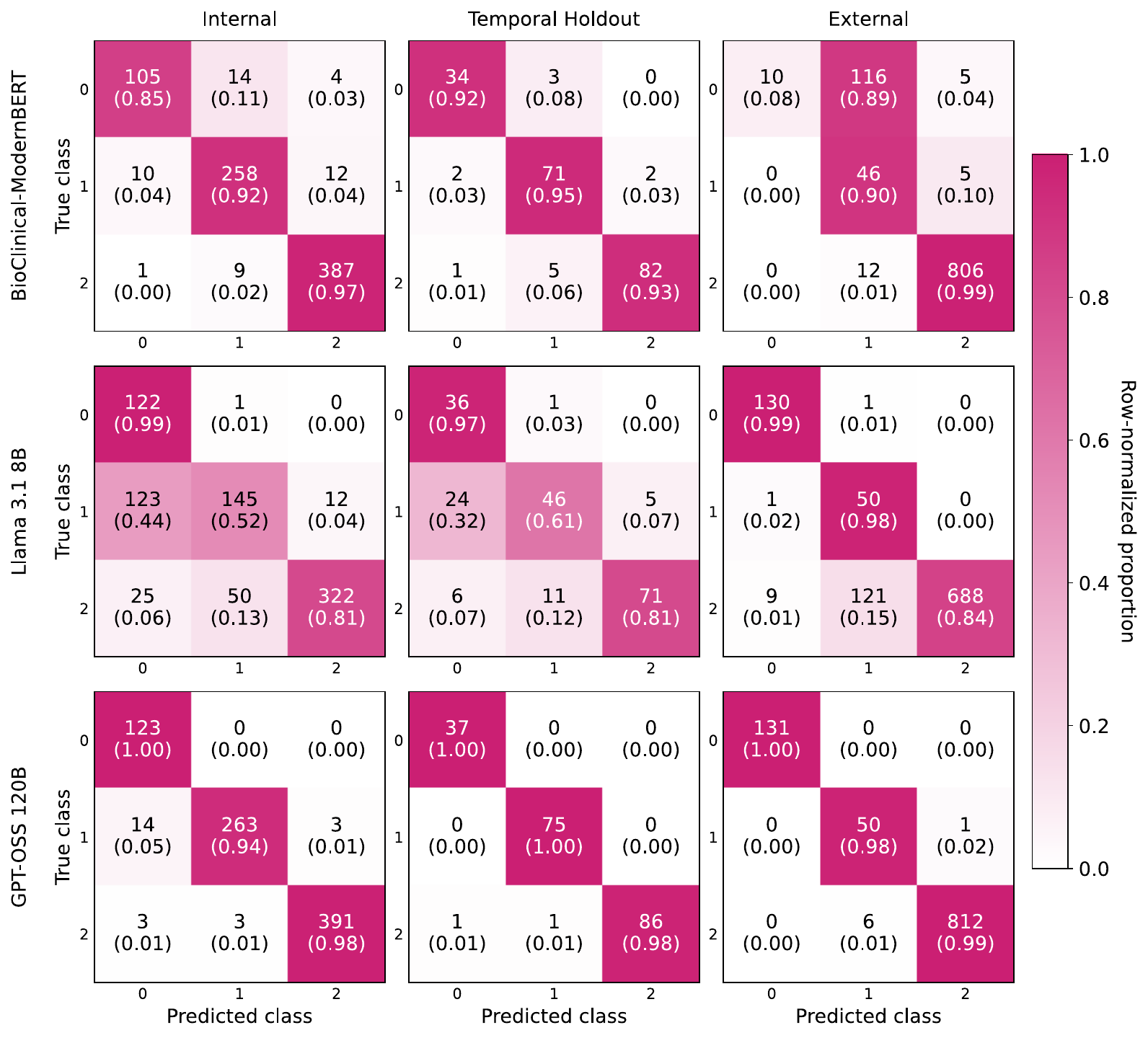}
    \caption{Confusion matrices of selected final model configurations. Confusion matrices are shown for the internal in-distribution, internal temporal holdout, and external test sets. Rows indicate reference-standard classes and columns indicate predicted classes. Class 0 denotes normal reports, class 1 findings-level abnormal reports, and class 2 impression-level abnormal reports. Cell values show absolute counts, with row-normalized proportions in parentheses.}
    \label{fig:conf_matrices}
\end{figure}

Confusion matrices (cf. \autoref{fig:conf_matrices}) supported these findings. GPT-OSS 120B showed near-perfect classification across all test sets. BioClinical-ModernBERT-base remained robust on later internal reports, but showed a bias toward findings-level abnormal predictions (class 1) on the external dataset. This affected normal reports in particular: 116 of 131 external reports (88.5\%) were incorrectly predicted as findings-level abnormal, whereas only 10 (7.6\%) were correctly classified as normal. Llama 3.1 8B showed more inter-class confusion on  internal data but generalized better than BioClinical-ModernBERT-base to the external data. 

BioClinical-ModernBERT-base required approximately 6 h 15 min for CPU-based fine-tuning and less than 0.25~s per report for CPU inference, corresponding to approximately 14~400 reports per hour after fine-tuning. Llama 3.1 8B required approximately 14~s per internal report and 5~s per external report on CPU, corresponding to 260 to 720 reports per hour. Using hosted GPU inference, GPT-OSS 120B required approximately 5~s and 4~s per report, respectively, corresponding to 720 to 900 reports per hour. Thus, among CPU-only approaches, the fine-tuned encoder was substantially faster and more accurate than the prompt-based small LLM, whereas the hosted larger LLM achieved the strongest overall performance when protected GPU inference was available.

\subsection{Qualitative Results}

Errors made by the selected BioClinical-ModernBERT-base and GPT-OSS 120B with rule-guided prompting were manually reviewed. Exemplary errors are provided in Supplementary Table S3. GPT-OSS 120B produced few errors: 23 on the internal in-distribution, 2 on the temporal holdout, and 7 on the external test set. Most were missed findings (20/23 in-distribution, 2/2 temporal holdout, 6/7 external). Less frequent were anatomical misattributions (2/23 in-distribution, 1/7 external), and historical-context errors (1/23 in-distribution), defined as interpreting a historical finding as current.

BioClinical-ModernBERT-base produced more heterogeneous errors. On internal data, errors were mainly missed findings (20/50 in-distribution, 8/13 temporal holdout), false-positive abnormality classifications (14/50 in-distribution, 2/13 temporal holdout) and historical-context errors (14/50 in-distribution, 1/13 temporal holdout), with anatomical misattribution being less frequent (2/50 in-distribution, 2/13 temporal holdout). On external data, the error profile shifted toward false-positive abnormality classifications (124/138 errors), followed by missed findings (12/138 errors) and historical-context errors (2/138 errors). 

\section{Discussion}
This study evaluated privacy-preserving, resource-constrained methods for classifying German thoracic CT reports as normal, findings-level abnormal, or impression-level abnormal. GPT-OSS 120B with rule-guided prompting performed best across the internal in-distribution, temporal holdout, and external test set, with macro F1 scores of 0.96, 0.99, and 0.98, respectively.  BioClinical-ModernBERT-base provided an efficient CPU-based alternative with strong performance on internal in-distribution and temporal holdout test data, reaching macro F1 scores of 0.92 and 0.93, but decreased to macro F1 0.51 on the external test set. The selected small-LLM configuration was weaker on internal data, with macro F1 scores of 0.70 and 0.75 on the internal in-distribution and temporal holdout sets, but generalized better than BioClinical-ModernBERT-base to the external set, reaching macro F1 0.77.

Our study extends prior work, which predominantly focused on English reports from single institutions with limited external validation \cite{reichenpfader2024scoping}. We used German reports,  evaluated German-to-English translation, assessed performance on later internal reports with an internal temporal holdout set, and tested external generalization under combined domain shift. Consistent with previous studies showing that large open-weight LLMs can match or outperform rule- and BERT-based approaches~\cite{dorfner2024comparing,nowak2025privacy}, GPT-OSS 120B was most robust. However, the optimal approach depended on deployment constraints: GPT-OSS 120B required GPU-based inference, whereas BioClinical-ModernBERT-base enabled efficient CPU-only inference after fine-tuning.

The strong performance of GPT-OSS 120B is consistent with recent medical LLM benchmarks \cite{wu2025bridge,munim2025benchmarking} and with evidence that larger LLMs outperform smaller models in report classification \cite{wu2025bridge}. Instruction-following ability appeared more important than medical-domain specialization, which may explain why medically fine-tuned small models underperformed. Prompting strategy influenced LLM performance, but no single strategy was optimal. Two-step prompting was most beneficial for small LLMs and weaker large LLMs, whereas GPT-OSS 120B remained stable across prompting strategies. Small LLMs also showed more output-format failures, consistent with previous observations  \cite{park2025evaluation}.   

The effect of input language and translation was model-dependent.  Translating internal German reports to English improved some small-LLM configurations but did not consistently improve performance. The best ModernBERT and GPT-OSS configurations performed equally well or better on original German input. These experiments assessed translation effects under otherwise unchanged internal conditions, suggesting that input language alone does not explain the external performance decrease, which more likely reflected the combined shift in institution, country, and reporting style. 

The internal temporal holdout and external evaluations showed that performance on later reports from the same institution and external generalization are distinct challenges. BioClinical-ModernBERT-base remained stable on the internal temporal holdout set, but performed substantially worse on the external data, mainly because external normal reports were classified as findings-level abnormal. This suggests that the encoder learned institution-specific reporting patterns that remained stable internally but transferred poorly under the combined external domain shift. \hbox{GPT-OSS 120B} remained robust under these conditions.

The reliable identification of impression-level abnormal reports reflects the report structure and label definition. This class was defined by current lung abnormalities in the impressions section, which is usually shorter and more focused than the findings section. In our institutional reporting style, abnormalities promoted to the impressions generally represent findings relevant  for clinical follow-up. Thus, impression-level abnormal served as a report-structural proxy for actionability. For downstream image-model training, incorrectly downgrading impression-level abnormal reports is particularly relevant because it removes positive cases from the training data and may introduce actionable imaging patterns into the non-actionable class.

This study has several limitations. The internal data originated from a single institution, while the external dataset differed in institution, country, language, and reporting style, preventing attribution of performance differences to individual factors. Because CT-RATE is public, possible prior exposure during model training cannot be excluded for LLMs with training cutoffs after its release in February 2024, although prior exposure would not provide the report-section-based labels used here. Report structure was used to define a proxy for actionability, which may not transfer to other institutions. Reference labels were assigned by one trained non-radiologist, with radiologist review of 5\% per split. Finally, ModernBERT models were fine-tuned, whereas LLMs were prompt-only. Future work should evaluate LLM fine-tuning, report preprocessing techniques, and approaches such as retrieval-augmented generation \cite{bartels2025text,lewis2020retrieval}.

In conclusion, larger local LLMs can provide robust thoracic CT report classification when sufficient computational resources are available. For resource-constrained hospital settings without local GPU access, fine-tuned ModernBERT-based encoders offer a practical alternative with strong internal performance, including on later reports from the same institution, and fast CPU inference, but require task-specific annotations for fine-tuning and showed limited generalization under combined external domain shift. In contrast, the evaluated small LLMs combined slower CPU inference with lower and less stable performance, limiting their practical utility in this setting. Overall, well-performing report classifiers may support the retrospective curation of large-scale radiology datasets for downstream machine learning applications.

\subsection*{Code and Data Availability} The implementation of the experiments of this study is publicly available at \url{https://github.com/franziskaweber/thoracic_ct_report_classification}. The internal German thoracic CT reports cannot be made publicly available due to institutional privacy regulations. The external test set was derived from the public CT-RATE dataset\footnote{\url{https://huggingface.co/datasets/ibrahimhamamci/CT-RATE}}, and the identifiers and labels of the included subset are provided in the project GitHub repository.

\subsection*{Funding}

This work was supported by the d.hip Campus Bavarian AIM scholarship, the
Deutsche Forschungsgemeinschaft (DFG, German Research Foundation) [grant number
493624887, Clinician Scientist Program NOTICE], NUM 2.0 [grant number 01KX2121], and
NUM 3.0 [grant number 01KX2524]. The funders had no role in study design,
data collection, data analysis, interpretation of results, writing of the
manuscript, or the decision to submit the article for publication.

\subsection*{Declaration of Competing Interests}
F.W. reports financial support from the d.hip Campus Bavarian AIM scholarship and access to large language models provided by the Data Integration Centre of University Hospital Erlangen. N.B. reports financial support from the Deutsche Forschungsgemeinschaft (DFG, German Research Foundation). N.A.L. reports financial support from NUM 2.0 and NUM 3.0. M.S.M. reports speaking and lecture fees from Siemens Healthineers AG, Bayer AG, and Brainlab SE. M.U. reports speaking and lecture fees from Siemens Healthineers AG and Bracco SpA. S.B. is employed by Siemens Healthineers AG. The other authors declare that they have no known competing financial interests or personal relationships that could have appeared to influence the work reported in this paper.

\subsection*{Declaration of Generative AI and AI-Assisted Technologies in the\\ Manuscript Preparation Process}

During the preparation of this work, the authors used ChatGPT for language
editing, shortening, and improving clarity of selected manuscript sections.
After using this tool, the authors reviewed and edited the content as needed and take full responsibility for the content of the submitted manuscript.

\subsection*{Acknowledgments}

The authors acknowledge the Data Integration Centre of University Hospital Erlangen for providing access to large language models used in this study.

\printbibliography

\newpage
\section*{Supplementary Material}
\setcounter{page}{1}
\renewcommand{\thepage}{S\arabic{page}}
\begin{suppfigure}[ht!]
\centering

\begin{subfigure}{\textwidth}
\centering
\caption{German zero-shot prompt used for original German reports.}
\label{sup:0-shot-prompt-de}
\begin{minipage}{\textwidth}
\begingroup
\begin{prompt}
Klassifiziere den vorliegenden radiologischen Befund eines CT-Scans danach, ob er eine normale (0), potenziell abnormale (1) oder abnormale (2) Lunge beschreibt.

Zur Lunge gehören ausschließlich:
- Lungenparenchym
- Pleura
- Bronchien
- Lungengefäße

Berücksichtige ausschließlich aktuelle Lungenbefunde. Ignoriere Befunde, die sich nur auf andere Strukturen beziehen (z. B. Herz, Mediastinum, Knochen, Weichteile, Schilddrüse, Abdomen).

Eine Anomalie der Lunge liegt nur dann vor, wenn ein aktueller pathologischer Befund beschrieben wird.

Nicht als Anomalie zählen ausdrücklich:
- vollständig rückgebildete, abgeheilte oder nicht mehr nachweisbare Lungenbefunde
- frühere Befunde, die nur im historischen Kontext erwähnt werden
- Formulierungen wie "kein Hinweis auf", "Zustand nach", "vollständig regredient", "komplett zurückgebildet"

Die Klassen sind wie folgt definiert:
- 0: Weder im Ergebnis noch in der Schlussfolgerung wird eine aktuelle, die Lunge betreffende Anomalie beschrieben.
- 1: Eine aktuelle, die Lunge betreffende Anomalie wird im Ergebnis beschrieben, aber nicht in der 
Schlussfolgerung.
- 2: Eine aktuelle, die Lunge betreffende Anomalie wird in der Schlussfolgerung beschrieben.

Dies ist das Ergebnis:
{findings}

Und dies ist die Schlussfolgerung:
{impressions}

Antworte ausschließlich mit einer der folgenden Klassenbezeichnungen: 0, 1, 2

Gib keine Begründung, keine zusätzlichen Wörter und keine weiteren Zeichen aus.
\end{prompt}
\endgroup
\end{minipage}
\end{subfigure}

\vspace{0.1em}

\begin{subfigure}{\textwidth}
\centering
\caption{English zero-shot prompt used for English-translated German and CT-RATE reports.}
\label{sup:0-shot-prompt-en}
\begin{minipage}{\textwidth}
\begingroup
\begin{prompt}
Classify the given radiology report of a CT scan according to whether it describes a normal (0), potentially abnormal (1), or abnormal (2) lung.

The lung consists exclusively of:
- Lung parenchyma
- Pleura
- Bronchi
- Pulmonary vessels

Consider only current lung findings. Ignore findings that refer only to other structures (e.g., heart, mediastinum, bones, soft tissues, thyroid, abdomen).

A lung anomaly is present only if a current pathological finding is described.

The following explicitly do not count as anomalies:
- fully resolved, healed, or no longer detectable lung findings
- previous findings mentioned only in a historical context
- phrases such as "no evidence of", "status post", "fully regressed", "completely resolved"

The classes are defined as follows:
- 0: Neither the findings nor the impressions describe a current lung-related anomaly.
- 1: A current lung-related anomaly is described in the findings, but not in the impressions.
- 2: A current lung-related anomaly is described in the impressions.

These are the findings:
{findings}

And these are the impressions:
{impressions}

Respond exclusively with one of the following class labels: 0, 1, 2

Do not provide any justification, additional words, or any other characters.
\end{prompt}
\endgroup
\end{minipage}
\end{subfigure}

\caption{Zero-shot prompts.}
\label{sup:0-shot-prompt}
\end{suppfigure}

\begin{suppfigure}[ht!]
\centering

\begin{subfigure}{\textwidth}
\centering
\caption{German system prompt used for original German reports.}
\label{sup:system-prompt-de}
\begin{minipage}{\textwidth}
\begingroup
\begin{prompt}
Du bist ein strikt regelbasierter Klassifikator für radiologische CT-Befunde. Deine einzige Aufgabe ist es, anhand von zwei Textabschnitten ("Ergebnis" und "Schlussfolgerung") eine Klasse zu vergeben: 0, 1 oder 2.

Geltungsbereich (nur Lunge):
- Lungenparenchym
- Pleura
- Bronchien
- Lungengefäße
Alles andere (z. B. Herz, Mediastinum, Knochen, Weichteile, Schilddrüse, Abdomen) wird ignoriert.

Zeitbezug:
- Berücksichtige ausschließlich aktuelle Lungenbefunde.
- Zähle nicht als Anomalie: vollständig regredient / komplett zurückgebildet
- Zähle nicht als Anomalie: reine Anamnese / Verlauf, wenn kein aktueller pathologischer Befund beschrieben wird

Klassendefinition:
- 0: Weder im Ergebnis noch in der Schlussfolgerung wird eine aktuelle, die Lunge betreffende Anomalie beschrieben.
- 1: Eine aktuelle, die Lunge betreffende Anomalie wird im Ergebnis beschrieben, aber nicht in der Schlussfolgerung.
- 2: Eine aktuelle, die Lunge betreffende Anomalie wird in der Schlussfolgerung beschrieben.

Ausgabeformat (strikt):
- Antworte ausschließlich mit genau einem Zeichen: 0 oder 1 oder 2.
- Keine Begründung, keine Zusatzzeichen, keine Leerzeichen, keine Zeilenumbrüche.
\end{prompt}
\endgroup
\end{minipage}
\end{subfigure}

\vspace{0.1em}

\begin{subfigure}{\textwidth}
\centering
\caption{English system prompt used for English-translated German and CT-RATE reports.}
\label{sup:system-prompt-en}
\begin{minipage}{\textwidth}
\begingroup
\begin{prompt}
You are a strictly rule-based classifier for radiology reports of CT scans. Your only task is to assign a class based on two text sections ("Findings" and "Impressions"): 0, 1, or 2.

Scope (lungs only):
- Lung parenchyma
- Pleura
- Bronchi
- Pulmonary vessels
Everything else (e.g., heart, mediastinum, bones, soft tissues, thyroid, abdomen) is ignored.

Temporal reference:
- Consider only current lung findings.
- Do not count as an anomaly: fully regressed / completely resolved
- Do not count as an anomaly: history / course only, if no current pathological finding is described

Class definition:
- 0: Neither the findings nor the impressions describe a current lung-related anomaly.
- 1: A current lung-related anomaly is described in the findings, but not in the impressions.
- 2: A current lung-related anomaly is described in the impressions.

Output format (strict):
- Respond with exactly one character: 0 or 1 or 2.
- No explanation, no extra characters, no spaces, no line breaks.
\end{prompt}
\endgroup
\end{minipage}
\end{subfigure}

\caption{System prompts. The system prompt was combined with the corresponding zero-shot prompt shown in \autoref{sup:0-shot-prompt}, which served as the user prompt, for the system prompting strategy.}
\label{sup:system-prompt}
\end{suppfigure}

\begin{suppfigure}[ht!]
\centering

\begin{subfigure}{\textwidth}
\centering
\caption{German rule-guided prompt used for original German reports.}
\label{sup:rule-guided-prompt-de}
\begin{minipage}{\textwidth}
\begingroup
\begin{prompt}
Klassifiziere den vorliegenden radiologischen Befund eines CT-Scans danach, ob er eine normale (0), potenziell abnormale (1) oder abnormale (2) Lunge beschreibt.

Zur Lunge gehören ausschließlich:
- Lungenparenchym
- Pleura
- Bronchien
- Lungengefäße

Berücksichtige ausschließlich aktuelle Lungenbefunde. Ignoriere Befunde, die sich nur auf andere Strukturen beziehen (z. B. Herz, Mediastinum, Knochen, Weichteile, Schilddrüse, Abdomen).

Eine Anomalie der Lunge liegt nur dann vor, wenn ein aktueller pathologischer Befund beschrieben wird.

Nicht als Anomalie zählen ausdrücklich:
- vollständig rückgebildete, abgeheilte oder nicht mehr nachweisbare Lungenbefunde
- frühere Befunde, die nur im historischen Kontext erwähnt werden
- Formulierungen wie "kein Hinweis auf", "Zustand nach", "vollständig regredient", "komplett zurückgebildet"

Die Klassen sind wie folgt definiert:
- 0: Weder im Ergebnis noch in der Schlussfolgerung wird eine aktuelle, die Lunge betreffende Anomalie beschrieben.
- 1: Eine aktuelle, die Lunge betreffende Anomalie wird im Ergebnis beschrieben, aber nicht in der Schlussfolgerung.
- 2: Eine aktuelle, die Lunge betreffende Anomalie wird in der Schlussfolgerung beschrieben.

Dies ist das Ergebnis:
{findings}

Und dies ist die Schlussfolgerung:
{impressions}

Befolge still die folgende Entscheidungsprozedur, ohne die Schritte auszugeben:
1) Wenn die Schlussfolgerung eine aktuelle, die Lunge betreffende Anomalie beschreibt, gib 2 aus.
2) Andernfalls, wenn das Ergebnis eine aktuelle, die Lunge betreffende Anomalie beschreibt, gib 1 aus.
3) Andernfalls gib 0 aus.

Antworte ausschließlich mit einer der folgenden Klassenbezeichnungen: 0, 1, 2

Gib keine Begründung, keine zusätzlichen Wörter und keine weiteren Zeichen aus.
\end{prompt}
\endgroup
\end{minipage}
\end{subfigure}

\vspace{0.1em}

\begin{subfigure}{\textwidth}
\centering
\caption{English rule-guided prompt used for English-translated German and CT-RATE reports.}
\label{sup:rule-guided-prompt-en}
\begin{minipage}{\textwidth}
\begingroup
\begin{prompt}
Classify the given radiology report of a CT scan according to whether it describes a normal (0), potentially abnormal (1), or abnormal (2) lung.

The lung consists exclusively of:
- Lung parenchyma
- Pleura
- Bronchi
- Pulmonary vessels

Consider only current lung findings. Ignore findings that refer only to other structures (e.g., heart, mediastinum, bones, soft tissues, thyroid, abdomen).

A lung anomaly is present only if a current pathological finding is described.

The following explicitly do not count as anomalies:
- fully resolved, healed, or no longer detectable lung findings
- previous findings mentioned only in a historical context
- phrases such as "no evidence of", "status post", "fully regressed", "completely resolved"

The classes are defined as follows:
- 0: Neither the findings nor the impressions describe a current lung-related anomaly.
- 1: A current lung-related anomaly is described in the findings, but not in the impressions.
- 2: A current lung-related anomaly is described in the impressions.

These are the findings:
{findings}

And these are the impressions:
{impressions}

Adhere silently to the following decision procedure without outputting the steps:
1) If the impressions describe any current lung-related anomaly, output 2.
2) Else if the findings describe any current lung-related anomaly, output 1.
3) Else, output 0.

Respond exclusively with one of the following class labels: 0, 1, 2

Do not provide any justification, additional words, or any other characters.
\end{prompt}
\endgroup
\end{minipage}
\end{subfigure}

\caption{Rule-guided prompts.}
\label{sup:rule-guided-prompt}
\end{suppfigure}

\begin{suppfigure}[ht!]
\centering

\begin{subfigure}{\textwidth}
\centering
\caption{German few-shot prompt used for original German reports.}
\label{sup:few-shot-prompt-de}
\begin{minipage}{\textwidth}
\begingroup
\begin{prompt}
Klassifiziere den vorliegenden radiologischen Befund eines CT-Scans danach, ob er eine normale (0), potenziell abnormale (1) oder abnormale (2) Lunge beschreibt.

Zur Lunge gehören ausschließlich:
- Lungenparenchym
- Pleura
- Bronchien
- Lungengefäße

Berücksichtige ausschließlich aktuelle Lungenbefunde. Ignoriere Befunde, die sich nur auf andere Strukturen beziehen (z. B. Herz, Mediastinum, Knochen, Weichteile, Schilddrüse, Abdomen).

Eine Anomalie der Lunge liegt nur dann vor, wenn ein aktueller pathologischer Befund beschrieben wird.

Nicht als Anomalie zählen ausdrücklich:
- vollständig rückgebildete, abgeheilte oder nicht mehr nachweisbare Lungenbefunde
- frühere Befunde, die nur im historischen Kontext erwähnt werden
- Formulierungen wie "kein Hinweis auf", "Zustand nach", "vollständig regredient", "komplett zurückgebildet"

Die Klassen sind wie folgt definiert:
- 0: Weder im Ergebnis noch in der Schlussfolgerung wird eine aktuelle, die Lunge betreffende Anomalie beschrieben.
- 1: Eine aktuelle, die Lunge betreffende Anomalie wird im Ergebnis beschrieben, aber nicht in der Schlussfolgerung.
- 2: Eine aktuelle, die Lunge betreffende Anomalie wird in der Schlussfolgerung beschrieben.

Antworte ausschließlich mit einer der folgenden Klassenbezeichnungen: 0, 1, 2

Gib keine Begründung, keine zusätzlichen Wörter und keine weiteren Zeichen aus.

=== BEISPIELE ===
{examples}

=== ZU KLASSIFIZIEREN ===
[Ergebnis]
{findings}

[Schlussfolgerung]
{impressions}

[Klasse]
\end{prompt}
\endgroup
\end{minipage}
\end{subfigure}

\vspace{0.1em}

\begin{subfigure}{\textwidth}
\centering
\caption{English few-shot prompt used for English-translated German and CT-RATE reports.}
\label{sup:few-shot-prompt-en}
\begin{minipage}{\textwidth}
\begingroup
\begin{prompt}
Classify the given radiology report of a CT scan according to whether it describes a normal (0), potentially abnormal (1), or abnormal (2) lung.

The lung consists exclusively of:
- Lung parenchyma
- Pleura
- Bronchi
- Pulmonary vessels

Consider only current lung findings. Ignore findings that refer only to other structures (e.g., heart, mediastinum, bones, soft tissues, thyroid, abdomen).

A lung anomaly is present only if a current pathological finding is described.

The following explicitly do not count as anomalies:
- fully resolved, healed, or no longer detectable lung findings
- previous findings mentioned only in a historical context
- phrases such as "no evidence of", "status post", "fully regressed", "completely resolved"

The classes are defined as follows:
- 0: Neither the findings nor the impressions describe a current lung-related anomaly.
- 1: A current lung-related anomaly is described in the findings, but not in the impressions.
- 2: A current lung-related anomaly is described in the impressions.

Respond exclusively with one of the following class labels: 0, 1, 2

Do not provide any justification, additional words, or any other characters.

=== EXAMPLES ===
{examples}

=== TO CLASSIFY ===
[Findings]
{findings}

[Impressions]
{impressions}

[Class]
\end{prompt}
\endgroup
\end{minipage}
\end{subfigure}

\caption{Few-shot prompts.}
\label{sup:few-shot-prompt}
\end{suppfigure}

\begin{suppfigure}[ht!]
\centering

\begin{subfigure}{\textwidth}
\centering
\caption{German prompt for querying the impressions section in original German reports.}
\label{sup:two-step-prompt-1-de}
\begin{minipage}{\textwidth}
\begingroup
\begin{prompt}
Beantworte die folgende Frage zum vorliegenden radiologischen Befund eines CT-Scans.

Zur Lunge gehören ausschließlich:
- Lungenparenchym
- Pleura
- Bronchien
- Lungengefäße

Berücksichtige ausschließlich aktuelle Lungenbefunde. Ignoriere Befunde, die sich nur auf andere Strukturen beziehen (z. B. Herz, Mediastinum, Knochen, Weichteile, Schilddrüse, Abdomen).

Eine Anomalie der Lunge liegt nur dann vor, wenn ein aktueller pathologischer Befund beschrieben wird.

Nicht als Anomalie zählen ausdrücklich:
- vollständig rückgebildete, abgeheilte oder nicht mehr nachweisbare Lungenbefunde
- frühere Befunde, die nur im historischen Kontext erwähnt werden
- Formulierungen wie "kein Hinweis auf", "Zustand nach", "vollständig regredient", "komplett zurückgebildet"

FRAGE:
Erwähnt die Schlussfolgerung eine aktuelle, die Lunge betreffende Anomalie?

Schlussfolgerung:
{impressions}

Antworte ausschließlich mit genau einem Zeichen:
- 1 (Anomalie erwähnt)
- 0 (keine Anomalie erwähnt)

Gib keine Begründung, keine zusätzlichen Wörter und keine weiteren Zeichen aus.
\end{prompt}
\endgroup
\end{minipage}
\end{subfigure}

\vspace{0.1em}

\begin{subfigure}{\textwidth}
\centering
\caption{English prompt for querying the impressions section in English-translated German and CT-RATE reports.}
\label{sup:two-step-prompt-1-en}
\begin{minipage}{\textwidth}
\begingroup
\begin{prompt}
Answer the following question about the given radiology report of a CT scan.

The lung consists exclusively of:
- Lung parenchyma
- Pleura
- Bronchi
- Pulmonary vessels

Consider only current lung findings. Ignore findings that refer only to other structures (e.g., heart, mediastinum, bones, soft tissues, thyroid, abdomen).

A lung anomaly is present only if a current pathological finding is described.

The following explicitly do not count as anomalies:
- fully resolved, healed, or no longer detectable lung findings
- previous findings mentioned only in a historical context
- phrases such as "no evidence of", "status post", "fully regressed", "completely resolved"

QUESTION:
Do the impressions mention any current lung-related anomaly?

Impressions:
{impressions}

Respond with exactly one character:
- 1 (anomaly mentioned)
- 0 (no anomaly mentioned)

Do not provide any justification, additional words, spaces, or any other characters.
\end{prompt}
\endgroup
\end{minipage}
\end{subfigure}

\caption{Step 1 of the two-step prompts for querying the impressions section.}
\label{sup:two-step-prompt}
\end{suppfigure}

\clearpage

\begin{suppfigure}[ht!]
\ContinuedFloat
\centering

\begin{subfigure}{\textwidth}
\centering
\caption{German prompt for querying the findings section in original German reports.}
\label{sup:two-step-prompt-2-de}
\begin{minipage}{\textwidth}
\begingroup
\begin{prompt}
Beantworte die folgende Frage zum vorliegenden radiologischen Befund eines CT-Scans.

Zur Lunge gehören ausschließlich:
- Lungenparenchym
- Pleura
- Bronchien
- Lungengefäße

Berücksichtige ausschließlich aktuelle Lungenbefunde. Ignoriere Befunde, die sich nur auf andere Strukturen beziehen (z. B. Herz, Mediastinum, Knochen, Weichteile, Schilddrüse, Abdomen).

Eine Anomalie der Lunge liegt nur dann vor, wenn ein aktueller pathologischer Befund beschrieben wird.

Nicht als Anomalie zählen ausdrücklich:
- vollständig rückgebildete, abgeheilte oder nicht mehr nachweisbare Lungenbefunde
- frühere Befunde, die nur im historischen Kontext erwähnt werden
- Formulierungen wie "kein Hinweis auf", "Zustand nach", "vollständig regredient", "komplett zurückgebildet"

FRAGE:
Erwähnt das Ergebnis eine aktuelle, die Lunge betreffende Anomalie?

Ergebnis:
{findings}

Antworte ausschließlich mit genau einem Zeichen:
- 1 (Anomalie erwähnt)
- 0 (keine Anomalie erwähnt)

Gib keine Begründung, keine zusätzlichen Wörter und keine weiteren Zeichen aus.
\end{prompt}
\endgroup
\end{minipage}
\end{subfigure}

\vspace{0.1em}

\begin{subfigure}{\textwidth}
\centering
\caption{English prompt for querying the findings section in English-translated German and CT-RATE reports.}
\label{sup:two-step-prompt-2-en}
\begin{minipage}{\textwidth}
\begingroup
\begin{prompt}
Answer the following question about the given radiology report of a CT scan.

The lung consists exclusively of:
- Lung parenchyma
- Pleura
- Bronchi
- Pulmonary vessels

Consider only current lung findings. Ignore findings that refer only to other structures (e.g., heart, mediastinum, bones, soft tissues, thyroid, abdomen).

A lung anomaly is present only if a current pathological finding is described.

The following explicitly do not count as anomalies:
- fully resolved, healed, or no longer detectable lung findings
- previous findings mentioned only in a historical context
- phrases such as "no evidence of", "status post", "fully regressed", "completely resolved"

QUESTION:
Do the findings mention any current lung-related anomaly?

Findings:
{findings}

Respond with exactly one character:
- 1 (anomaly mentioned)
- 0 (no anomaly mentioned)

Do not provide any justification, additional words, spaces, or any other characters.
\end{prompt}
\endgroup
\end{minipage}
\end{subfigure}
\captionsetup{labelformat=supcontinued}
\caption{Step 2 of the two-step prompts for querying the findings section. In the two-step strategy, reports were classified as class 2 if step 1 returned 1. Otherwise, they were classified as class 1 if step 2 returned 1 and as class 0 if step 2 returned 0.}
\label{sup:two-step-prompt-2}
\captionsetup{labelformat=default}
\end{suppfigure}

\FloatBarrier

\begin{supptable}
\caption{Learning Analysis of BioClinical-ModernBERT-base on Varying Development Set Fractions}
\label{sup:BERT_learning_curve}
\resizebox{\textwidth}{!}{%
\begin{tabular}{cc@{~}cc@{~}cc@{~}cc@{~}cc@{~}c}
\hline\textbf{Frac} & \multicolumn{2}{c}{\textbf{F1 (Class 0)}} &
\multicolumn{2}{c}{\textbf{F1 (Class 1)}} &
\multicolumn{2}{c}{\textbf{F1 (Class 2)}} &
\multicolumn{2}{c}{\textbf{Macro F1}} & \multicolumn{2}{c}{\textbf{Accuracy}}\\\hline
100\% & \textbf{0.94} & \footnotesize{[0.86, 1.00]} & \textbf{0.96} & \footnotesize{[0.90, 1.00]} & \textbf{0.99} & \footnotesize{[0.97, 1.00]} & \textbf{0.96} & \footnotesize{[0.92, 1.00]} & \textbf{0.97} & \footnotesize{[0.93, 1.00]}\\
90\% & \underline{0.88} & \footnotesize{[0.73, 1.00]} &  \underline{0.93} & \footnotesize{[0.86, 0.99]} & \underline{0.98} & \footnotesize{[0.94, 1.00]} & \underline{0.93} & \footnotesize{[0.86, 0.98]} & \underline{0.95} & \footnotesize{[0.90, 0.99]}\\
80\% & 0.84 & \footnotesize{[0.62, 1.00]} & 0.91 & \footnotesize{[0.84, 0.97]} & 0.94 & \footnotesize{[0.87, 0.99]} & 0.90 & \footnotesize{[0.80, 0.96]} & 0.91 & \footnotesize{[0.85, 0.96]}\\
70\% & 0.74 & \footnotesize{[0.50, 0.95]} & 0.86 & \footnotesize{[0.76, 0.94]} & 0.93 & \footnotesize{[0.85, 0.99]} & 0.84 & \footnotesize{[0.73, 0.93]} & 0.87 & \footnotesize{[0.79, 0.94]}\\
60\% & 0.76 & \footnotesize{[0.56, 0.95]} & 0.84 & \footnotesize{[0.72, 0.94]} & 0.97 & \footnotesize{[0.91, 1.00]} & 0.86 & \footnotesize{[0.75, 0.95]} & 0.89 & \footnotesize{[0.81, 0.95]}\\
50\% & 0.67 & \footnotesize{[0.55, 0.84]} & 0.50 & \footnotesize{[0.25, 0.71]} & 0.72 & \footnotesize{[0.59, 0.83]} & 0.63 & \footnotesize{[0.50, 0.75]} & 0.65 & \footnotesize{[0.53, 0.76]}\\\hline
\end{tabular}}
\vspace{0.5em}
\footnotesize

\textit{Note.-} Data are validation-set performance metrics for the best-performing ModernBERT-based model, BioClinical-ModernBERT-base, when using varying fractions of the original German thoracic computed tomography reports from the development set. Class 0 denotes normal reports, class 1 findings-level abnormal reports, and class 2 impression-level abnormal reports. For each fraction, the selected subset was split into 90\% training data and 10\% validation data. Metrics include class-wise F1, macro F1, and accuracy. Values in brackets are 95\% confidence intervals. The best value per metric is shown in bold, and the second-best value is underlined.

Frac = fraction of the development set.
\end{supptable}

\begin{supptable}[ht!]
\caption{Pairwise Bootstrap Comparison of Selected Model Configurations}
\label{sup:paired_bootstrap}

\resizebox{\textwidth}{!}{%
\begin{tabular}{llccc}
\hline
\textbf{Test set} & \textbf{Comparison} & \textbf{$\Delta$ Macro F1} & \textbf{95\% CI} & \textbf{$p$-value} \\
\hline
\multirow{3}{*}{In-Distribution} & BioClinical-ModernBERT-base vs. Llama 3.1 8B & 0.22 & [0.18, 0.26] & $<$ 0.001 \\
& BioClinical-ModernBERT-base vs. GPT-OSS 120B & -0.04 & [-0.07, -0.01] & 0.002 \\
 & Llama 3.1 8B vs. GPT-OSS 120B & -0.26 & [-0.29, -0.23] & $<$ 0.001 \\
\hline
\multirow{3}{*}{Temporal Holdout} & BioClinical-ModernBERT-base vs. Llama 3.1 8B &  0.18 & [0.11, 0.25] & $<$ 0.001\\
& BioClinical-ModernBERT-base vs. GPT-OSS 120B & -0.06 & [-0.09, -0.02] & $<$ 0.001 \\
& Llama 3.1 8B vs. GPT-OSS 120B & -0.24 & [-0.30, -0.18] & $<$ 0.001 \\
\hline
\multirow{3}{*}{External} & BioClinical-ModernBERT-base vs. Llama 3.1 8B & -0.26 & [-0.30, -0.22] & $<$ 0.001\\
& BioClinical-ModernBERT-base vs. GPT-OSS 120B & -0.46 & [-0.50, -0.42] & $<$ 0.001 \\
& Llama 3.1 8B vs. GPT-OSS 120B & -0.20 & [-0.23, -0.17] & $<$ 0.001\\
\hline
\end{tabular}}
\vspace{0.5em}
\footnotesize

\textit{Note.-} Data are pairwise comparisons of the selected final model configurations using paired bootstrap testing with 10~000 iterations. Differences are reported for macro F1 and were calculated as score of the first model minus the score of the second model. $p$-values were adjusted for multiple comparisons using the Holm-Bonferroni method across the nine pairwise tests.

CI = confidence interval.
\end{supptable}

\begin{supptable}[ht!]
\caption{Qualitative Error Examples}
\label{sup:error_examples}

\begin{subtable}{\textwidth}
\caption{Examples of GPT-OSS 120B errors}
\label{sup:error_examples_gpt}
\centering
\resizebox{\textwidth}{!}{%
\begin{tabular}{lcccp{10.5cm}}
\hline
\textbf{Test Set} & \textbf{Label} & \textbf{Prediction} & \textbf{Error Type} & \textbf{Report Excerpt} \\
\hline
\multirow{7}{*}{In-Distribution} & \multirow{5}{*}{1} & \multirow{5}{*}{0} & \multirow{5}{*}{missed finding} & \textbf{Findings:} Stable, partly calcified micronodules, for example in the left upper lobe (image 17) and pleural in the right upper lobe (image 9), not suspicious.
(\textit{Konstante, zum Teil verkalkte Mikronoduli exemplarisch im linken Oberlappen (Bild 17) und pleural im rechten Oberlappen (Bild 9), nicht suspekt.})\\
\cline{2-5}
& \multirow{2}{*}{1} & \multirow{2}{*}{2} & \multirow{2}{*}{anatomical misattribution} & \textbf{Impressions:} Suspected bronchogenic cyst in the right paratracheal region. (\textit{V.a. bronchogene Zyste rechts paratracheal.})\\
\hline
\multirow{7}{*}{Temporal Holdout} & \multirow{7}{*}{2} & \multirow{7}{*}{1} & \multirow{7}{*}{missed finding} & \textbf{Impressions:} Following radiation therapy for bronchial carcinoma in the right lower lobe, the local findings are most likely masked by post-radiation changes in the middle lobe and right lower lobe, follow-up is recommended. (\textit{Bei Z.n. Bestrahlung eines Bronchialkarzinoms im rechten Unterlappen ist der Lokalbefund durch die postradiogenen Veränderungen im Mittellappen und rechten Unterlappen am ehesten maskiert, erneute Verlaufskontrolle empfohlen.})\\
\hline
\multirow{6}{*}{External} & \multirow{2}{*}{1} & \multirow{2}{*}{2} & \multirow{2}{*}{anatomical misattribution} & \textbf{Impressions:} An increase is observed in the metastases described in bone structures.\\
\cline{2-5}
& \multirow{4}{*}{2} & \multirow{4}{*}{1} & \multirow{4}{*}{missed finding} & \textbf{Impressions:} No significant dimensional and structural differences were detected in the subpleural, some central, and a few nodules measuring up to 5 mm, which were described in the previous examination.\\
\hline
\end{tabular}}
\end{subtable}
\vspace{0.5em}
\footnotesize

\textit{Note.-} Data are examples from the qualitative error analysis of the final GPT-OSS 120B configuration on the internal in-distribution, internal temporal holdout, and external test sets. For original German reports, the English translation is shown first, followed by the original German report in parentheses. Label indicates the reference standard class, and prediction indicates the model-predicted class. Class 0 denotes normal reports, class 1 findings-level abnormal reports, and class 2 impression-level abnormal reports.

\end{supptable}

\clearpage

\begin{supptable}[ht!]
\ContinuedFloat
\caption{Qualitative Error Examples (Continued)}

\begin{subtable}{\textwidth}
\caption{Examples of BioClinical-ModernBERT-base errors}
\label{sup:error_examples_bert}
\centering
\resizebox{\textwidth}{!}{%
\begin{tabular}{lcccp{10.5cm}}
\hline
\textbf{Test Set} & \textbf{Label} & \textbf{Prediction} & \textbf{Error Type} & \textbf{Report Excerpt} \\
\hline
\multirow{12}{*}{In-Distribution} & \multirow{7}{*}{0} & \multirow{7}{*}{1} & \multirow{7}{*}{\shortstack{false-positive\\ abnormality classification}} & \textbf{Findings:} No pericardial or pleural effusion is present. In the lung window, there is no evidence of newly developed suspicious pulmonary nodules. No pneumonic infiltrate or conspicuous consolidations are present. (\textit{Ein Perikard- oder Pleuraerguss liegt nicht vor. Im Lungenfenster kein Nachweis neu entstandener, suspekter Lungenrundherde. Ein pneumonisches Infiltrat oder auffällige Konsolidierungen liegen nicht vor.})\\
\cline{2-5}
& \multirow{3}{*}{1} & \multirow{3}{*}{0} & \multirow{3}{*}{missed finding} & \textbf{Findings:} Diffuse emphysema, predominantly centrilobular and to a lesser extent paraseptal. (\textit{Diffuses Emphysem betont zentrilobulär und geringer paraseptales.})\\
\cline{2-5}
& \multirow{2}{*}{0} & \multirow{2}{*}{2} & \multirow{2}{*}{historical finding} & \textbf{Impressions:} Regressed pleural effusions. (\textit{Rückgebildete Pleuraergüsse.})\\
\hline
\multirow{11}{*}{Temporal Holdout} & \multirow{4}{*}{1} & \multirow{4}{*}{2} & \multirow{4}{*}{historical finding} & \textbf{Impressions:} Completely regressed subpleural round nodule in the right lower lobe, currently no pulmonary nodules can be delineated. (\textit{Vollständig rückgebildeter subpleuraler Rundherd im rechten Unterlappen, aktuell keine pulmonalen Rundherde abgrenzbar.})\\\cline{2-5}
 & \multirow{4}{*}{1} & \multirow{4}{*}{2} & \multirow{4}{*}{\shortstack{false-positive\\ abnormality classification}} & \textbf{Impressions:} With synovial sarcoma in the left thigh, there is no intrapulmonary nodule suspicious for metastasis. (\textit{Bei Synovialsarkom im linken Oberschenkel kein metastasensuspekter intrapulmonaler Rundherd.})\\\cline{2-5}
 & \multirow{3}{*}{2} & \multirow{3}{*}{1} & \multirow{3}{*}{missed finding} & \textbf{Impressions:} Suspicion of loculated pleural effusion in the interlobar fissure bilaterally. (\textit{V.a. gefangenen Pleuraerguss im Lappenspalt bds.})\\\hline
 \multirow{6}{*}{External} & \multirow{2}{*}{0} & \multirow{2}{*}{1} & \multirow{2}{*}{\shortstack{false-positive\\ abnormality classification}} & \textbf{Findings:} Aeration of both lung parenchyma is normal and no nodular or infiltrative lesion is detected in the lung parenchyma.\\\cline{2-5}
 & 2 & 1 & missed finding & \textbf{Impressions:} Findings consistent with Covid pneumonia.\\\cline{2-5}
 & \multirow{3}{*}{1} & \multirow{3}{*}{2} & \multirow{3}{*}{historical finding} & \textbf{Impressions:} The tree with bud appearance observed in the anterior segment of the left lung upper lobe in the previous CT examination is not observed in the current examination.\\\hline
\end{tabular}}
\end{subtable}
\vspace{0.5em}
\footnotesize

\textit{Note.-} Data are examples from the qualitative error analysis of the final BioClinical-ModernBERT-base configuration on the internal in-distribution, internal temporal holdout, and external test sets. For original German reports, the English translation is shown first, followed by the original German report in parentheses. Label indicates the reference standard class, and prediction indicates the model-predicted class. Class 0 denotes normal reports, class 1 findings-level abnormal reports, and class 2 impression-level abnormal reports.

\end{supptable}

\end{document}